\let\TeXyear\year
\documentclass{ieeeaccess}

\PassOptionsToPackage{dvipsnames}{xcolor}

\usepackage{cite}
\let\citep\cite

\usepackage{amsmath,amsfonts,amssymb}
\usepackage{bm}
\usepackage{bbm}
\usepackage{nicefrac}       %
\usepackage[utf8]{inputenc} %

\usepackage{xcolor}
\usepackage{color, colortbl}
\makeatletter
\def\IEEEAxcolorize#1#2#3{%
  \expandafter\let\expandafter\IEEEA@tmp\csname\string\color@#1\endcsname
  \expandafter\edef\csname\string\color@#1\endcsname{\noexpand\xcolor@{}{\IEEEA@tmp}{#2}{#3}}}
\IEEEAxcolorize{accessblue}{cmyk}{1,0.3,0,0.2}
\IEEEAxcolorize{greycolor}{cmyk}{0,0,0,.8}
\IEEEAxcolorize{grey}{cmyk}{0,0,0,.1}
\makeatother
\let\IEEEAyear\year\let\year\TeXyear
\usepackage{tikz} %
\usetikzlibrary{arrows.meta}
\let\year\IEEEAyear
\makeatletter
\expandafter\pgfutil@addpdfresource@colorspaces\expandafter{\the\PANTONE}
\makeatother

\usepackage{booktabs}       %
\usepackage{graphicx}
\usepackage{multirow}
\usepackage[calc]{adjustbox}
\usepackage{tabularx}
\usepackage{makecell}
\usepackage{array}
\usepackage[normalem]{ulem}
\usepackage{arydshln}
\usepackage{stfloats}
\usepackage{url}
\usepackage{verbatim}
\usepackage{enumitem}
\usepackage{wrapfig}
\usepackage{textcomp}
\usepackage{marvosym}
\usepackage{algorithm}
\usepackage{algorithmic}
\makeatletter
\renewcommand\fs@ruled{%
  \def\@fs@cfont{\bfseries}\let\@fs@capt\floatc@ruled
  \def\@fs@pre{{\color{black}\hrule height.8pt depth0pt}\kern2pt}%
  \def\@fs@post{\kern2pt{\color{black}\hrule}\relax}%
  \def\@fs@mid{\kern2pt{\color{black}\hrule}\kern2pt}%
  \let\@fs@iftopcapt\iftrue}
\makeatother
\floatstyle{ruled}\restylefloat{algorithm}

\renewcommand{\algorithmiccomment}[1]{\bgroup\hfill$\triangleright$~#1\egroup}

\makeatletter
\def\hlinewd#1{%
    \noalign{\ifnum0=`}\fi\hrule \@height #1 %
    \futurelet\reserved@a\@xhline}
\makeatother

\definecolor{Red}{rgb}{1,0,0}
\definecolor{Blue}{rgb}{0,0,0.8}
\definecolor{Green}{rgb}{0,0.7,0.2}
\definecolor{airforceblue}{rgb}{0.36, 0.54, 0.66}
\definecolor{ao(english)}{rgb}{0.0, 0.5, 0.0}
\definecolor{azure(colorwheel)}{rgb}{0.0, 0.5, 1.0}
\definecolor{crimson}{rgb}{0.86, 0.08, 0.24}
\definecolor{darkcerulean}{rgb}{0.03, 0.27, 0.49}
\definecolor{cobalt}{rgb}{0.0, 0.28, 0.67}
\definecolor{rosegold}{rgb}{0.72, 0.43, 0.47}
\definecolor{orange-red}{rgb}{1.0, 0.27, 0.0}
\definecolor{mountainmeadow}{rgb}{0.19, 0.73, 0.56}
\definecolor{malachite}{rgb}{0.04, 0.85, 0.32}
\definecolor{darkblue}{rgb}{0.0, 0.0, 0.55}
\definecolor{customblue}{rgb}{0.2, 0.35, 0.8}
\definecolor{gg}{gray}{0.9}

\newcommand{\eat}[1]{{}}

\newcommand{\best}[1]{{\fontseries{b}\selectfont\boldmath #1}}

\usepackage{hyperref}
\hypersetup{hidelinks}  %
\hypersetup{linktoc=all}
\usepackage[all]{hypcap}

\usepackage[nameinlink]{cleveref}
\crefname{figure}{Fig.}{Figs.}
\Crefname{figure}{Fig.}{Figs.}
\crefname{table}{Table}{Tables}
\Crefname{table}{Table}{Tables}
\crefname{algorithm}{Algorithm}{Algorithms}
\Crefname{algorithm}{Algorithm}{Algorithms}
\crefname{appendix}{Appendix}{Appendices}
\Crefname{appendix}{Appendix}{Appendices}
\creflabelformat{equation}{#2\textup{#1}#3}
\crefname{assumption}{assumption}{assumptions}

\makeatletter
\AtBeginDocument{\DeclareMathVersion{bold}
\SetSymbolFont{operators}{bold}{T1}{times}{b}{n}
\SetSymbolFont{NewLetters}{bold}{T1}{times}{b}{it}
\SetMathAlphabet{\mathrm}{bold}{T1}{times}{b}{n}
\SetMathAlphabet{\mathit}{bold}{T1}{times}{b}{it}
\SetMathAlphabet{\mathbf}{bold}{T1}{times}{b}{n}
\SetMathAlphabet{\mathtt}{bold}{OT1}{pcr}{b}{n}
\SetSymbolFont{symbols}{bold}{OMS}{cmsy}{b}{n}
\renewcommand\boldmath{\@nomath\boldmath\mathversion{bold}}}
\makeatother

\def\BibTeX{{\rm B\kern-.05em{\sc i\kern-.025em b}\kern-.08em
    T\kern-.1667em\lower.7ex\hbox{E}\kern-.125emX}}

\DeclareFontShape{T1}{formata}{m}{sl}{<->ssub * formata/m/it}{}
\DeclareFontShape{T1}{formata}{b}{it}{<->ssub * formata/b/n}{}

\AddToHook{env/IEEEbiography/before}{\ifdefined\phantomsection\phantomsection\fi}
\makeatletter\expandafter\patchcmd\csname\string\IEEEbiography\endcsname{plus 1fil}{plus 0pt}{}{\PackageWarning{main}{biography skip not patched}}\makeatother
\makeatletter\def\@IEEEBIOskipN{0.5\baselineskip}\makeatother
\makeatletter\def\EOD{\ifaccesseditors\else\hspace*{\fill}\mbox{\rotatebox{90}{\includegraphics[width=0.5em]{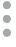}}}\fi\global\eoddefinedtrue}\makeatother
\patchcmd{\thebibliography}{\clubpenalty4000\widowpenalty4000\interlinepenalty500}{\clubpenalty150\widowpenalty150\interlinepenalty0}{}{\PackageWarning{main}{bibliography penalties not patched}}

\usepackage{etoolbox}
\makeatletter
\patchcmd{\thebibliography}{\addcontentsline{toc}{section}{\refname}}%
  {\phantomsection\addcontentsline{toc}{section}{\refname}}{}{}
\patchcmd{\@maketitle}{\noindent\box99}{\noindent\makebox[\linewidth][l]{\box99}}{}{}
\patchcmd{\@maketitle}{\noindent\box88}{\noindent\makebox[\linewidth][l]{\box88}}{}{}
\def\IEEEA@quietfoot{%
  \let\IEEEA@oddfoot\@oddfoot \let\IEEEA@evenfoot\@evenfoot
  \def\@oddfoot{\hfuzz=\maxdimen\IEEEA@oddfoot\hfil}%
  \def\@evenfoot{\hfuzz=\maxdimen\IEEEA@evenfoot\hfil}}
\g@addto@macro\ps@titlepage{\IEEEA@quietfoot}
\g@addto@macro\ps@headings{\IEEEA@quietfoot}
\AtBeginEnvironment{thebibliography}{\hbadness=10000 }
\makeatother

\begin{document}

\bstctlcite{BSTcontrol}

\history{Date of publication xxxx 00, 0000, date of current version xxxx 00, 0000.}
\doi{10.1109/ACCESS.2026.0429000}

\title{Frozen Task Modules as Router Views for Rehearsal-Free Class-Incremental Learning}

\author{\uppercase{Haeyong Kang}, \IEEEmembership{Member, IEEE}}

\address{Duksung Women's University, Seoul 01369, Republic of Korea (e-mail: hykang@duksung.ac.kr)}

\markboth
{Kang: Frozen Task Modules as Router Views for Rehearsal-Free Class-Incremental Learning}
{Kang: Frozen Task Modules as Router Views for Rehearsal-Free Class-Incremental Learning}

\corresp{Corresponding author: Haeyong Kang (e-mail: hykang@duksung.ac.kr).}

\begin{abstract}
Rehearsal-free class-incremental learners often adapt a frozen Transformer with one module per task. Per-task adaptation faces two problems. (1)~\textbf{Routing bound.} A wrong task assignment excludes the true class. In an analytic learner, per-task low-rank adaptation improves accuracy by up to 10.33 percentage points with true task labels, whereas the improvement under predicted routing does not exceed 1.61 points. (2)~\textbf{Incomparable heads.} Task-specific heads score disjoint class sets, which precludes direct comparison of head scores. Consequently, direct score comparison cannot exploit the adapted features of the task modules for task assignment. To exploit the adapted features for routing and thereby address both problems, this paper proposes \textbf{Router Views}, which turn frozen task modules into routers. Trained task modules remain frozen and continue to accumulate ridge-regression statistics as later tasks arrive. Sequential routing then combines heads that score the same remaining classes, making head scores comparable. Router Views offer three advantages: no stored images, no separately trained router or score calibration, and extra computation only for uncertain images through a task-margin gate. Extensive experiments on five benchmarks demonstrate that Router Views significantly improve the accuracy of the analytic learner by up to 2.16 points, with lower forgetting and less than twice the original inference cost. Applied to a prompt-based learner without retraining, Router Views also improve accuracy by up to 1.48 points.
\end{abstract}


\titlepgskip=-6pt

\maketitle

\section{Introduction}\label{sec:intro}

Continual learning (CL) acquires new knowledge across tasks while retaining earlier knowledge~\cite{ThrunS1995,rusu2016progressive,zenke2017continual,hassabis2017neuroscience}; however, updates on new tasks can degrade earlier predictions~\cite{McCloskey1989}. Rehearsal-free class-incremental learning (CIL) methods build on pre-trained Vision Transformers (ViTs)~\cite{dosovitskiy2020image} with trainable prompts~\cite{wang2022learning,wang2022dualprompt,Smith_2023_CVPR,wang2022s,wang2023HiDe,le2025NoRGa}, adapters~\cite{zhou2024expandable,sun2025mos,wang2025integrating}, or analytic classifiers such as RanPAC's ridge head~\cite{mcdonnell2023ranpac}. Many prompt-based and adapter-based methods apply parameter-efficient fine-tuning (PEFT) to the frozen backbone with one module per task. Such per-task adaptation, however, requires task routing (TR) at test time and faces two problems: a routing bound and incomparable heads.

\definecolor{okblue}{HTML}{0072B2}
\definecolor{okorange}{HTML}{E69F00}
\begin{figure*}[!t]
\centering
\tikzset{
  cpic/.style={font=\footnotesize, >={Stealth[length=3pt]}},
  cbox/.style={rounded corners=1.5pt, minimum height=0.32cm, align=center, inner sep=1.5pt, line width=0.5pt},
  cfroz/.style={cbox, draw=black!55, fill=black!7},
  cmod/.style={cbox, draw=okblue, fill=okblue!13},
  ccell/.style={minimum width=0.27cm, minimum height=0.27cm, inner sep=0pt, line width=0.4pt},
  cellg/.style={ccell, draw=black!60, fill=black!35},
  cellD/.style={ccell, draw=okblue!80!black, fill=okblue!80},
  cellL/.style={ccell, draw=okblue!80!black, fill=okblue!25},
  cellN/.style={ccell, draw=black!35, densely dotted, fill=white},
  carr/.style={->, draw=black!70, line width=0.5pt},
  croute/.style={->, draw=okorange!85!black, line width=0.7pt, dashed},
  cframe/.style={draw=okorange!85!black, line width=0.7pt, dashed, rounded corners=2pt},
  cnote/.style={font=\footnotesize, align=left, anchor=west, text=black!75},
  crnote/.style={font=\footnotesize, align=left, anchor=west, text=okorange!70!black},
}
\newcommand{\cptrow}[4]{%
  \node[#2, minimum width=1.25cm] at (1.35, #1) {#3};
  \foreach \c [count=\i] in {#4} \node[cell\c] at ({1.95+0.33*\i}, #1) {};}
\newcommand{\cptshared}[1]{%
  \useasboundingbox (-0.05, -4.0) rectangle (5.8, 0.2);
  \node (x) at (2.07, 0) {$\bm{x}$};
  \node[cfroz, minimum width=2.69cm] (vit) at (2.07, -0.55) {frozen ViT};
  \draw[carr] (x) -- (vit);
  \foreach \i in {1,...,4} \node at ({1.95+0.33*\i}, -1.08) {$\mathcal{C}_{\i}$};
  \node (th) at (1.35, -3.15) {$\hat t$};
  \node[crnote] at (1.55, -3.15) {#1};
  \node[cmod, minimum width=2.69cm] (dec) at (2.07, -3.75) {$\mathcal{U}_{\hat t}$, $\bm{W}_{\hat t}$: class in $\mathcal{C}_{\hat t}$};
  \draw[carr] (th) -- (th |- dec.north);
  \node (y) at (3.9, -3.75) {$\hat y$};
  \draw[carr] (dec) -- (y);
  \draw[carr] (vit.south -| th) -- (1.35, -1.26);}
{\footnotesize Cells where the head was fitted:\quad
\tikz[baseline=-0.6ex]\node[cellg]{}; RanPAC's features\qquad
\tikz[baseline=-0.6ex]\node[cellD]{}; module, own task\qquad
\tikz[baseline=-0.6ex]\node[cellL]{}; frozen module, later tasks\qquad
\tikz[baseline=-0.6ex]\node[cellN]{}; never seen\par}\vspace{4pt}
\begin{minipage}[b]{0.33\textwidth}
\centering
\begin{tikzpicture}[cpic]
\cptshared{task of RanPAC's best class}
\cptrow{-1.42}{cfroz}{RanPAC, $\bm{W}$}{g,g,g,g}
\node[cnote] at (3.55, -1.42) {one head,\\all classes};
\draw[croute] (1.35, -1.58) -- (th);
\node[cnote] at (1.55, -2.3) {modules classify only,\\hence routing bounds the gain};
\end{tikzpicture}\\[2pt]
\small (a) RanPAC's head routes
\end{minipage}\hfill
\begin{minipage}[b]{0.33\textwidth}
\centering
\begin{tikzpicture}[cpic]
\cptshared{task of the best score or entropy}
\cptrow{-1.42}{cmod}{$\mathcal{U}_1$, $\bm{W}_1$}{D,N,N,N}
\cptrow{-1.82}{cmod}{$\mathcal{U}_2$, $\bm{W}_2$}{N,D,N,N}
\cptrow{-2.22}{cmod}{$\mathcal{U}_3$, $\bm{W}_3$}{N,N,D,N}
\cptrow{-2.62}{cmod}{$\mathcal{U}_4$, $\bm{W}_4$}{N,N,N,D}
\draw[cframe] (2.12, -1.25) rectangle (3.44, -2.79);
\node[font=\normalsize\bfseries, text=okorange!85!black] at (3.62, -2.02) {?};
\node[cnote] at (3.76, -2.02) {each head knows\\one task; hence\\the scores compare\\different classes};
\draw[croute] (1.35, -2.78) -- (th);
\end{tikzpicture}\\[2pt]
\small (b) Per-task heads compared
\end{minipage}\hfill
\begin{minipage}[b]{0.33\textwidth}
\centering
\begin{tikzpicture}[cpic]
\cptshared{first step that stops, else $t$}
\cptrow{-1.42}{cfroz}{RanPAC, $\bm{W}$}{g,g,g,g}
\cptrow{-1.82}{cmod}{$\mathcal{U}_1$, $\bm{V}_1$}{D,L,L,L}
\cptrow{-2.22}{cmod}{$\mathcal{U}_2$, $\bm{V}_2$}{N,D,L,L}
\cptrow{-2.62}{cmod}{$\mathcal{U}_3$, $\bm{V}_3$}{N,N,D,L}
\draw[cframe] (2.45, -1.25) rectangle (3.44, -2.39);
\node[crnote] at (3.55, -1.42) {stop if $\delta\geq\kappa_t$};
\node[cnote] at (3.55, -1.82) {step 1};
\node[crnote] at (3.55, -2.22) {step 2};
\node[cnote] at (3.55, -2.62) {step 3};
\draw[okorange!85!black, line width=0.5pt] (0.68, -1.66) -- (0.6, -1.66) -- (0.6, -2.78) -- (0.68, -2.78);
\node[rotate=90, font=\footnotesize, text=okorange!70!black] at (0.42, -2.22) {if $\delta<\kappa_t$};
\draw[croute] (1.35, -2.78) -- (th);
\end{tikzpicture}\\[2pt]
\small (c) Router Views (ours)
\end{minipage}
\caption{\small \textbf{TR after session $t=4$.} Rows show each head's class coverage for (a) RanPAC routing, (b) direct comparison of per-task heads, and (c) Router Views with shared coverage at each step.}
\label{fig:concept}
\end{figure*}
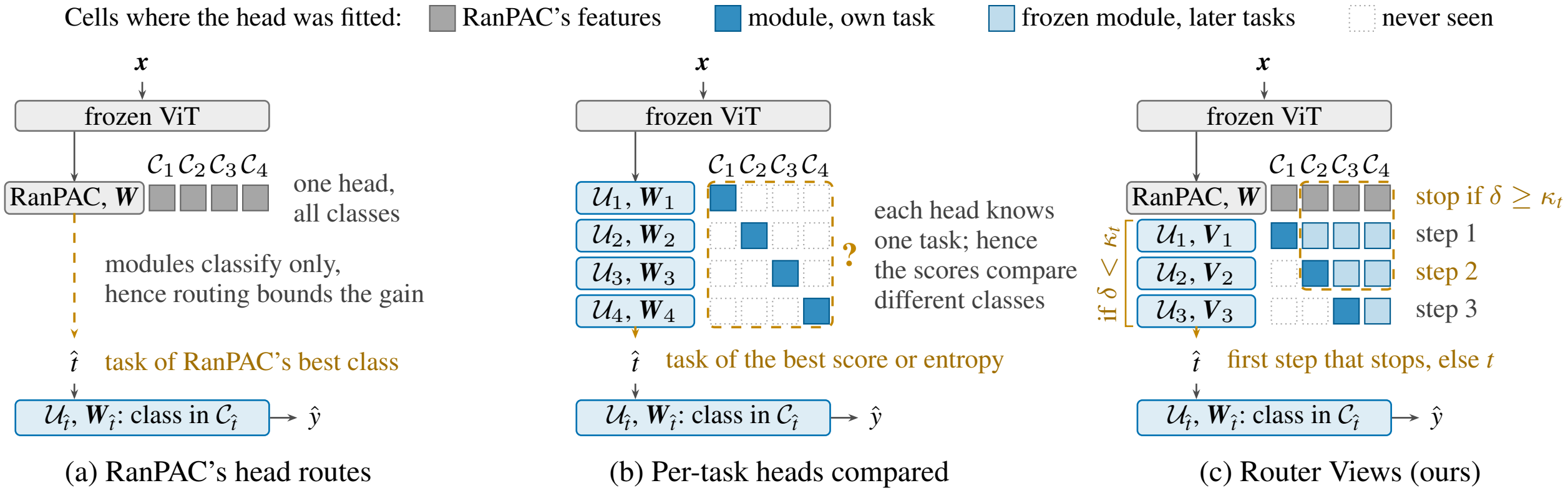

The first problem is the routing bound: a wrong task assignment excludes the true class. CIL accuracy thus factors into task-identification (task-ID) accuracy and the accuracy among correctly routed images~\cite{kim2022theoretical}, \Cref{fig:concept}(a). A stronger per-task module raises only the second factor; consequently, the gain of per-task adaptation under predicted routing remains well below the gain with true task labels.

The second problem is incomparable heads. Although routing by the task modules would exploit the adapted features, task-specific heads score disjoint class sets, \Cref{fig:concept}(b). Direct comparison of head scores therefore yields lower task-ID accuracy than RanPAC's own routing. Existing methods instead learn a separate router~\cite{aljundi2017expert,wang2023HiDe}, select modules by entropy~\cite{wortsman2020supermasks,wang2025integrating}, or calibrate head scores~\cite{lin2024class}. However, a learned router requires training beyond the task modules, entropy-based selection evaluates the image under the full set of modules, and calibration relies on additional class statistics.

To address the limitations of existing remedies, this paper proposes \textbf{Router Views}, which turn frozen task modules into routers instead of adding a separate router. As later tasks arrive, the training images pass through the frozen modules, and a ridge head per module accumulates statistics over the classes from the module's task onward, \Cref{fig:concept}(c). Sequential routing from the first task then compares heads that score the same remaining classes, which renders head scores comparable by construction rather than by calibration. A gate on RanPAC's task margin evaluates the views only for uncertain images and thus complements rather than replaces RanPAC's routing.

Router Views offer four advantages. First, the views store no images, owing to the incremental accumulation of ridge statistics as tasks arrive. Second, routing requires neither a separately trained router nor score calibration, given that the frozen modules already provide adapted features and the sequential order aligns the class sets. Third, the gate spends extra floating-point operations (FLOPs) only on uncertain images. Fourth, the views apply to different per-task PEFT modules, including low-rank adaptation (LoRA) and weight masks, and to the prompts of an existing learner, NoRGa, without retraining.

\noindent
This paper makes three contributions.
\begin{itemize}[leftmargin=*]
    \item A diagnosis of two TR problems that limit per-task adaptation, the routing bound and incomparable heads.
    \item Router Views, which turn frozen task modules into exemplar-free routers through accumulated ridge statistics, sequential routing, and a task-margin gate, without a learned router or score calibration.
    \item A per-image evaluation on five CIL benchmarks that removes the batch-level prompt sharing of released prompt-based test code and compares Router Views with RanPAC and with prompt-based and adapter-based methods.
\end{itemize}

\section{Related Work}\label{sec:related}

CL methods mitigate catastrophic forgetting~\cite{McCloskey1989,ThrunS1995} by constraining updates~\cite{Kirkpatrick2017,chaudhry2020continual,Jung2020,titsias2019functional,mirzadeh2020linear,Saha2021}, replaying stored examples~\cite{rebuffi2017icarl,Lopez-Paz2017,riemer2018learning,chaudhry2018efficient,buzzega2020dark}, or allocating task-specific parameters~\cite{mallya2018piggyback,Serra2018,li2019learn,wortsman2020supermasks,kang2022forget}. With pre-trained Transformers~\cite{dosovitskiy2020image,radford2021learning}, rehearsal-free CIL methods instead adapt a frozen backbone through PEFT: prompts selected or weighted per image~\cite{wang2022learning,wang2022dualprompt,Smith_2023_CVPR,wang2022s,wang2023HiDe,gao2024cprompt,qiao2024prompt,le2025NoRGa}, adapters~\cite{houlsby2019parameter} shared across tasks~\cite{tan2024semantically} or added as tasks arrive~\cite{zhou2024expandable,sun2025mos,wang2025integrating,wang2025self}, LoRA~\cite{hu2021lora,wu2025sdlora}, activation rescaling or shifting~\cite{liu2022tfew,lian2022scaling}, and binary~\cite{mallya2018piggyback,Serra2018,wortsman2020supermasks,kang2022forget}, soft~\cite{kang2022soft}, or real-valued masks~\cite{kang2024softtf}. A complementary line classifies with class statistics of frozen features: SimpleCIL~\cite{zhou2023revisiting} uses class prototypes, Cao et al.~\cite{cao2026statistics} study class-wise statistics, and ACIL~\cite{zhuang2022acil} and RanPAC~\cite{mcdonnell2023ranpac} fit closed-form classifiers from accumulated statistics. Router Views combine the two lines: per-task modules supply adapted features, and RanPAC's accumulated statistics turn the frozen modules into routers. The experiments use LoRA, dense additive updates, and multiplicative masks as task modules.

\begin{table*}[!t]
\begin{center}
\caption{\small \textbf{Test-time routing with task-specific components.} Final-session cost per image is in backbone passes or, for Router Views, FLOPs relative to RanPAC across the benchmarks in \Cref{tab:main_cil_time}. Here $\mathcal{T}$ is the number of tasks.}
\label{tab:routing}
\footnotesize
\setlength{\tabcolsep}{3pt}
\renewcommand{\arraystretch}{1.15}  %
\newcolumntype{P}[1]{>{\raggedright\arraybackslash}p{#1}}
\begin{tabular}{@{}l P{94pt} P{108pt} P{108pt} c P{66pt}@{}}
\toprule
\textbf{Method} & \textbf{Per task} & \textbf{Routing at test time} & \textbf{Kept for old classes} & \textbf{Replay} & \textbf{Cost} \\
\midrule
Expert Gate~\cite{aljundi2017expert} & expert network, autoencoder & best reconstruction, hard & --- & no & one expert after all autoencoders \\
SupSup~\cite{wortsman2020supermasks} & binary supermask & entropy gradient of a mask mixture & --- & no & 2, with a backward pass \\
TPL~\cite{lin2024class} & HAT mask & soft weights from a likelihood ratio & class centroids, a covariance per task & yes & $\mathcal{T}$ \\
EASE~\cite{zhou2024expandable} & adapter & none, all adapters concatenated & prototypes in every adapter's subspace & no & $\mathcal{T}$ \\
MOS~\cite{sun2025mos} & adapter, merged by a moving average & task of the first adapter, refined to agree & prototypes, class means and covariances & no & $\mathcal{T}+1$ \\
TUNA~\cite{wang2025integrating} & adapter and a merged adapter & least entropy over all classes & class means and variances & no & $\mathcal{T}+1$ \\
SEMA~\cite{wang2025self} & adapters added on demand & learned soft router in every layer & --- & no & 1 \\
FDC~\cite{xu2026distribution} & head on a shared encoder & calibrated head scores & subspaces, residual and affinity statistics, prototypes & no & 1 or 2 \\
\rowcolor{gg} \best{Router Views} & LoRA, ridge head & frozen views in sequence, gated by RanPAC's margin & a ridge head per view & no & $1.63$--$1.94\times$ RanPAC FLOPs \\
\bottomrule
\end{tabular}
\end{center}
\vspace{-0.1in}
\end{table*}

Per-task modules require TR, which selects or combines modules at test time, and Kim et al.~\cite{kim2022theoretical} decompose CIL accuracy into task identification and within-task prediction. \Cref{tab:routing} compares test-time routing strategies, which fall into four groups. Learned routers train components beyond the task modules, as in Expert Gate~\cite{aljundi2017expert}, HiDe-Prompt~\cite{wang2023HiDe}, Generate to Discriminate~\cite{byun2025expert}, and mixture-of-experts adapters~\cite{wang2025self,yu2024boosting}. Selection and aggregation rules weight modules by entropy gradients in SupSup~\cite{wortsman2020supermasks}, entropy in TUNA~\cite{wang2025integrating} and SAFE~\cite{zhao2024safe}, and prediction consistency in MOS~\cite{sun2025mos}. Calibration adjusts head scores with likelihood ratios in TPL~\cite{lin2024class} or with stored subspace and residual statistics in the concurrent FDC~\cite{xu2026distribution}. Routing-free designs score prototypes in the features of all adapters, as in EASE~\cite{zhou2024expandable}, or evaluate a single final model, as in SD-LoRA~\cite{wu2025sdlora}. Router Views follow a different principle: the frozen task modules act as routers through ridge statistics accumulated for later classes, and sequential routing compares only heads that cover the same candidate classes. Router Views therefore require neither a trained router, a selection heuristic, nor score calibration.

\section{Preliminaries}\label{sec:prelim}

\subsection{Problem Statement}
A model learns a sequence of tasks $\mathcal{D}_1,\dots,\mathcal{D}_{\mathcal{T}}$. Task $t$ contains $n_t$ labeled images $\{(\bm{x}_i^t,y_i^t)\}_{i=1}^{n_t}$ from class set $\mathcal{C}_t$. The class sets are disjoint. Training uses only the current task's data and retains no earlier images. CIL predicts among all classes seen thus far without a task label at test time. Task-incremental learning (TIL) supplies the task label. Evaluation processes each test image independently.

\subsection{RanPAC}\label{sub_sec:ranpac}
RanPAC~\cite{mcdonnell2023ranpac} adapts a pre-trained ViT $f_{\bm{\theta}}$ in the first session and then freezes the backbone. Published RanPAC configurations use AdaptFormer~\cite{chen2022adaptformer} or SSF~\cite{lian2022scaling}, depending on the benchmark, \Cref{app:exp_details}. A fixed random projection $\bm{W}_{\mathrm{rp}}\in\mathbb{R}^{D\times M}$ maps each image to $\varphi(\bm{x})=\max\big(\bm{0},f_{\bm{\theta}}(\bm{x})\,\bm{W}_{\mathrm{rp}}\big)$, with $M=10{,}000$.

RanPAC fits the ridge classifier $\bm{W}=(\bm{G}+\lambda\bm{I})^{-1}\bm{Q}$ over all observed classes. RanPAC accumulates $\bm{G}=\sum\bm{H}^{\top}\bm{H}$ and $\bm{Q}=\sum\bm{H}^{\top}\bm{Y}$ across sessions, with one projected feature vector per row of $\bm{H}$ and one one-hot label per row of $\bm{Y}$. The accumulated statistics recover the ridge solution over all observed training images without retaining the images.

\subsection{Per-Task Modules}\label{sub_sec:modules}
Task $t$ adds a module $\mathcal{U}_t$ to the query, key, value, and output projections $\bm{\theta}^P\in\mathbb{R}^{D\times D}$, $P\in\{Q,K,V,O\}$, in blocks $\mathcal{L}_m=$ L[10,11,12] of ViT-B/16, \Cref{fig:dual_soft}(b). Three parameterizations define the task module.
\begin{equation}\label{eq:forms}
\begin{gathered}
\bm{\theta}^{P}+\bm{B}_t^{P}\bm{A}_t^{P},\qquad
\bm{\theta}^{P}+\Delta\bm{W}_t^{P},\\
\bm{\theta}^{P}\odot\bm{m}_t^{P}=\bm{\theta}^{P}+\bm{\theta}^{P}\odot\big(\bm{m}_t^{P}-\mathbf{1}\big).
\end{gathered}
\end{equation}
LoRA~\cite{hu2021lora} uses $\bm{B}_t^P\in\mathbb{R}^{D\times r}$ and $\bm{A}_t^P\in\mathbb{R}^{r\times D}$, with $\bm{B}_t^P$ initialized to zero. The mask additive uses a dense update $\Delta\bm{W}_t^P$ initialized to zero. The mask product~\cite{kang2024softtf} uses an elementwise mask $\bm{m}_t^P$ initialized to one. All three start at the frozen backbone's function. The mask product represents an additive update scaled by $\bm{\theta}^P$. The mask product reaches the same weights as the mask additive at nonzero frozen entries and scales each gradient step by the corresponding frozen weight.

Rank-8 LoRA is the default. Rank-8 LoRA matches the other forms in accuracy with $8Dr|\mathcal{L}_m|\approx0.15$M entries per task, approximately 2\% of the $4D^2|\mathcal{L}_m|\approx7.08$M entries in either mask, \Cref{tab:forms}. For backbone $f_{\mathcal{U}}$ with module $\mathcal{U}$, the projected feature is $\varphi(\bm{x};\mathcal{U})=\max\big(\bm{0},f_{\mathcal{U}}(\bm{x})\,\bm{W}_{\mathrm{rp}}\big)$. RanPAC uses $\varphi(\bm{x})=\varphi(\bm{x};\varnothing)$.

Training for task $t$ optimizes $\mathcal{U}_t$ and a temporary zero-initialized linear head $g_t$ over $\mathcal{C}_t$ on a random 80\% training split $\mathcal{D}_t^{\mathrm{fit}}$.
\begin{equation}\label{eq:objective}
\min_{\mathcal{U}_t,\,g_t}\;\frac{1}{|\mathcal{D}_t^{\mathrm{fit}}|}\sum_{(\bm{x},y)\in\mathcal{D}_t^{\mathrm{fit}}}\mathcal{L}_{\mathrm{CE}}\big(g_t(f_{\mathcal{U}_t}(\bm{x})),\,y\big),
\end{equation}
Training starts a fresh Adam optimizer for each task and maintains the backbone, RanPAC's first-session module, and earlier task modules frozen. The remaining 20\% of the training data is used to select learning rates, \Cref{app:exp_details}.

After training, $g_t$ is discarded and $\mathcal{U}_t$ is frozen. The next step fits the ridge head $\bm{W}_t=(\bm{H}_t^\top\bm{H}_t+\lambda_t\bm{I})^{-1}\bm{H}_t^\top\bm{Y}_t$ on all training images from task $t$. The rows of $\bm{H}_t$ contain $\varphi(\bm{x};\mathcal{U}_t)$, and the rows of $\bm{Y}_t$ contain one-hot labels over $\mathcal{C}_t$. RanPAC's validation rule selects $\lambda_t$. RanPAC's routing head is updated on $\varphi(\bm{x})$. The module for the selected task $\hat{t}$ predicts the class as follows.
\begin{equation}\label{eq:ranpac_pred}
\hat{y}=\operatorname*{argmax}_{c\in\mathcal{C}_{\hat{t}}}\,\big[\varphi(\bm{x};\mathcal{U}_{\hat{t}})\,\bm{W}_{\hat{t}}\big]_c .
\end{equation}
RanPAC selects $\hat{t}=\tau(\hat{c})$, where $\tau(c)$ is the task of class $c$ and $\hat{c}=\operatorname*{argmax}_{c}\,[\varphi(\bm{x})\,\bm{W}]_c$ is the predicted class among all classes seen thus far.

\subsection{Routing Bounds the Gain}\label{sub_sec:task_inference}
A wrong task assignment excludes the true class. For each task, CIL accuracy is therefore the fraction of correctly routed images multiplied by classification accuracy among correctly routed images. The mean of the per-task products gives the mean per-task accuracy (ACC) of \Cref{sec:exp}. Under fixed routing, a task-specific module can improve accuracy only on correctly routed images. \Cref{sub_sec:why} quantifies the routing bound on the adapter host.

\begin{table}[!t]
\begin{center}
\caption{\small \textbf{Per-task modules on the attention projections of L[10--12].} ACC averages five benchmarks under fixed RanPAC routing or gated Router Views. Shading marks the default and bold marks the best value in each column.}
\label{tab:forms}
\setlength{\tabcolsep}{2pt}
\resizebox{0.99\columnwidth}{!}{
\begin{tabular}{l l r@{}l c c c c}
\toprule
 & & & & \multicolumn{2}{c}{\textbf{Params. ($\downarrow$)}} & \multicolumn{2}{c}{\textbf{ACC ($\uparrow$)}} \\
\cmidrule(lr){5-6}\cmidrule(lr){7-8}
\textbf{Form} & \textbf{Weight} & \multicolumn{2}{c}{\textbf{Start}} & \textbf{{\shortstack{Per\\task}}} & \textbf{{\shortstack{Ten\\tasks}}} & \textbf{{\shortstack{RanPAC's\\task}}} & \textbf{{\shortstack{Router\\views}}} \\
\midrule
\rowcolor{gg} LoRA, $r=8$ & $\bm{\theta}+\bm{B}_t\bm{A}_t$ & $\bm{B}_t={}$ & $\mathbf{0}$ & \best{0.15M} & \best{1.47M} & 80.42 & \best{81.53} \\
Mask additive & $\bm{\theta}+\Delta\bm{W}_t$ & $\Delta\bm{W}_t={}$ & $\mathbf{0}$ & 7.08M & 70.8M & \best{80.46} & 81.04 \\
Mask product & $\bm{\theta}\odot\bm{m}_t$ & $\bm{m}_t={}$ & $\mathbf{1}$ & 7.08M & 70.8M & 80.45 & 81.42 \\
\bottomrule
\end{tabular}}
\end{center}
\vspace{-0.1in}
\end{table}

\section{Router Views}\label{sec:method}
Router Views extend RanPAC's accumulated ridge statistics to features from frozen per-task modules. Inference uses sequential routing on low-margin images. \Cref{fig:dual_soft}(a) shows the inference path, and \Cref{alg:algo_train,alg:algo_test} specify training and inference.

\definecolor{okblue}{HTML}{0072B2}
\definecolor{okorange}{HTML}{E69F00}
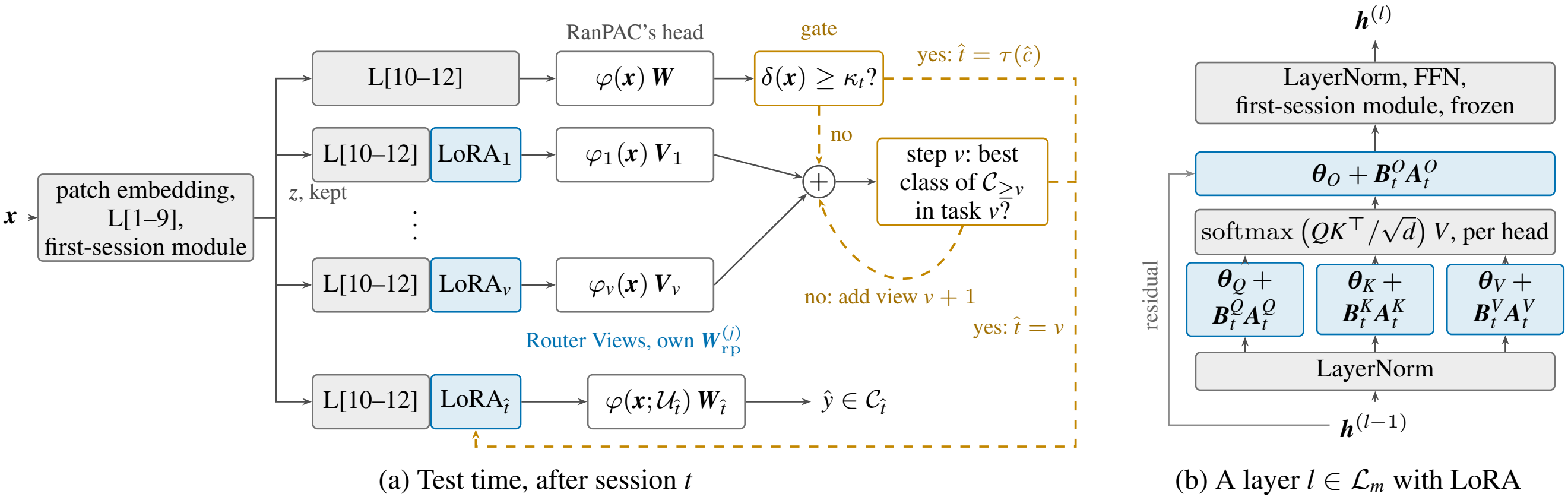
\begin{figure*}[!t]
\centering
\tikzset{
  rvpic/.style={font=\footnotesize, >={Stealth[length=3pt]}},
  box/.style={rounded corners=1.5pt, minimum height=0.6cm, align=center, inner sep=2pt, line width=0.5pt},
  frozen/.style={box, draw=black!55, fill=black!7},
  masked/.style={box, draw=okblue, fill=okblue!13},
  head/.style={box, draw=black!55, fill=white},
  arr/.style={->, draw=black!70, line width=0.5pt},
  route/.style={->, draw=okorange!85!black, line width=0.7pt, dashed},
  routeline/.style={draw=okorange!85!black, line width=0.7pt, dashed},
}
\begin{minipage}[b]{0.705\textwidth}
\centering
\begin{tikzpicture}[rvpic]
\node (x) at (0, 0) {$\bm{x}$};
\node[frozen, minimum width=1.9cm] (base) at (1.5, 0) {patch embedding,\\L[1--9],\\first-session module};
\coordinate (z) at (2.95, 0);
\draw[arr] (x) -- (base);
\draw[line width=0.5pt, draw=black!70] (base.east) -- (z);
\node[font=\scriptsize, text=black!70, anchor=south west] at (2.98, 0.03) {$\bm{z}$, kept};
\node[frozen, minimum width=2.3cm, anchor=west] (b0) at (3.35, 1.55) {L[10--12]};
\node[frozen, minimum width=1.3cm, anchor=west] (b1f) at (3.35, 0.7) {L[10--12]};
\node[masked, minimum width=1.0cm, anchor=west] (b1) at (b1f.east) {LoRA$_1$};
\node (bd) at (4.5, 0.02) {$\vdots$};
\node[frozen, minimum width=1.3cm, anchor=west] (bvf) at (3.35, -0.75) {L[10--12]};
\node[masked, minimum width=1.0cm, anchor=west] (bv) at (bvf.east) {LoRA$_v$};
\foreach \n in {b0, b1f, bvf} \draw[arr] (z) |- (\n.west);
\node[head, minimum width=1.75cm] (h0) at (6.95, 1.55) {$\varphi(\bm{x})\,\bm{W}$};
\node[head, minimum width=1.75cm] (h1) at (6.95, 0.7) {$\varphi_1(\bm{x})\,\bm{V}_1$};
\node[head, minimum width=1.75cm] (hv) at (6.95, -0.75) {$\varphi_v(\bm{x})\,\bm{V}_v$};
\draw[arr] (b0) -- (h0);
\draw[arr] (b1) -- (h1);
\draw[arr] (bv) -- (hv);
\node[head, draw=okorange!85!black, minimum width=1.25cm] (gate) at (9.0, 1.55) {$\delta(\bm{x})\geq\kappa_t$?};
\draw[arr] (h0) -- (gate);
\node[font=\scriptsize, text=okorange!70!black, anchor=south] at (gate.north) {gate};
\node[circle, draw=black!70, inner sep=0.5pt, line width=0.5pt] (sum) at (9.0, 0.4) {$+$};
\draw[route] (gate) -- node[right, font=\scriptsize, text=okorange!70!black] {no} (sum);
\foreach \n in {h1, hv} \draw[arr] (\n.east) -- (sum);
\node[font=\scriptsize, text=black!70, anchor=south] at (h0.north) {RanPAC's head};
\node[font=\scriptsize, text=okblue, anchor=north] at (6.95, -1.08) {Router Views, own $\bm{W}_{\mathrm{rp}}^{(j)}$};
\node[head, draw=okorange!85!black, minimum width=1.9cm] (dec) at (10.6, 0.4) {step $v$: best\\class of $\mathcal{C}_{\geq v}$\\in task $v$?};
\draw[arr] (sum) -- (dec);
\draw[route] (dec.south) to[out=-110, in=-70, looseness=1.6] node[below, font=\scriptsize, text=okorange!70!black, pos=0.5] {no: add view $v+1$} (sum.south);
\node[frozen, minimum width=1.3cm, anchor=west] (btf) at (3.35, -2.05) {L[10--12]};
\node[masked, minimum width=1.0cm, anchor=west] (bt) at (btf.east) {LoRA$_{\hat t}$};
\node[head, minimum width=1.75cm] (ht) at (7.3, -2.05) {$\varphi(\bm{x};\mathcal{U}_{\hat t})\,\bm{W}_{\hat t}$};
\node (y) at (9.4, -2.05) {$\hat y\in\mathcal{C}_{\hat t}$};
\path (dec.east) ++(0.3, 0) coordinate (rr);
\draw[routeline] (gate.east) -- node[above, font=\scriptsize, text=okorange!70!black] {yes: $\hat t=\tau(\hat c)$} (gate.east -| rr) -- (rr);
\draw[route] (dec.east) -- (rr) -- ++(0, -2.95) node[pos=0.55, left, font=\scriptsize, text=okorange!70!black] {yes: $\hat t=v$} -| (bt.south);
\draw[arr] (z) |- (btf.west);
\draw[arr] (bt) -- (ht);
\draw[arr] (ht) -- (y);
\end{tikzpicture}\\[3pt]
\small (a) Test time, after session $t$
\end{minipage}\hfill
\begin{minipage}[b]{0.275\textwidth}
\centering
\begin{tikzpicture}[rvpic]
\node (hin) at (1.45, -2.45) {$\bm{h}^{(l-1)}$};
\node[frozen, minimum width=4.0cm, minimum height=0.42cm] (ln1) at (1.45, -1.85) {LayerNorm};
\node[masked, minimum width=1.3cm] (q) at (0.0, -1.05) {$\bm{\theta}_Q\,+$\\[1.5pt]$\bm{B}_t^Q\bm{A}_t^Q$};
\node[masked, minimum width=1.3cm] (k) at (1.45, -1.05) {$\bm{\theta}_K\,+$\\[1.5pt]$\bm{B}_t^K\bm{A}_t^K$};
\node[masked, minimum width=1.3cm] (v) at (2.9, -1.05) {$\bm{\theta}_V\,+$\\[1.5pt]$\bm{B}_t^V\bm{A}_t^V$};
\node[frozen, minimum width=4.0cm, minimum height=0.42cm] (att) at (1.45, -0.3) {$\operatorname{softmax}\big(QK^{\top}/\sqrt{d}\big)\,V$, per head};
\node[masked, minimum width=4.0cm, minimum height=0.48cm] (o) at (1.45, 0.35) {$\bm{\theta}_O+\bm{B}_t^O\bm{A}_t^O$};
\node[frozen, minimum width=4.0cm, minimum height=0.42cm] (ffn) at (1.45, 1.25) {LayerNorm, FFN,\\first-session module, frozen};
\node (hout) at (1.45, 2.1) {$\bm{h}^{(l)}$};
\draw[arr] (hin) -- (ln1);
\foreach \n in {q, k, v} {\draw[arr] (ln1.north -| \n) -- (\n); \draw[arr] (\n) -- (att.south -| \n);}
\draw[arr] (att) -- (o);
\draw[arr] (o) -- (ffn);
\draw[arr] (ffn) -- (hout);
\draw[arr, black!45] (hin.west) -- (-0.85, -2.45) |- (o.west);
\node[font=\scriptsize, text=black!60, rotate=90, anchor=south] at (-0.85, -1.0) {residual};
\end{tikzpicture}\\[3pt]
\small (b) A layer $l\in\mathcal{L}_m$ with LoRA
\end{minipage}
\caption{\small \textbf{LoRA Router Views on RanPAC.} (a) Sequential routing reuses L[1--9] and runs when $\delta(\bm{x})<\kappa_t$, \Cref{eq:seq_route}. (b) LoRA within a block with layer normalization (LayerNorm) and a feed-forward network (FFN).}
\label{fig:dual_soft}
\end{figure*}
\subsection{Frozen Modules as Views}\label{sub_sec:coupling}
Each view $j\leq u$ processes the training images of task $u$ using the frozen module $\mathcal{U}_j$. The current module $\mathcal{U}_u$ joins the views after training and freezing. Each view updates ridge statistics $\bm{G}_j$ and $\bm{Q}_j$ from projected features.
\begin{equation}\label{eq:view_feat}
\varphi_j(\bm{x})=\max\big(\bm{0},\,f_{\mathcal{U}_j}(\bm{x})\,\bm{W}_{\mathrm{rp}}^{(j)}\big),
\end{equation}
Each view draws an independent projection $\bm{W}_{\mathrm{rp}}^{(j)}$ using RanPAC's procedure. After session $t$, the view head $\bm{V}_j=(\bm{G}_j+\lambda\bm{I})^{-1}\bm{Q}_j$ is the ridge solution under $\mathcal{U}_j$ on tasks $j$ through $t$, using RanPAC's $\lambda$. The accumulated statistics require no stored images. Freezing $\mathcal{U}_j$ maintains a consistent feature representation across sessions.

\subsection{Sequential Routing}\label{sub_sec:seq_route}
Routing begins at task 1. At step $v$, the router sums scores from RanPAC and views 1 through $v$ over $\mathcal{C}_{\geq v}$, the classes of tasks $v$ through $t$.
\begin{equation}\label{eq:seq_route}
\hat{c}_v=\operatorname*{argmax}_{c\in\mathcal{C}_{\geq v}}\Big[\varphi(\bm{x})\,\bm{W}+\sum_{j=1}^{v}\varphi_j(\bm{x})\,\bm{V}_j\Big]_c .
\end{equation}
If $\tau(\hat{c}_v)=v$, the sequence selects $\hat{t}=v$. Otherwise the sequence advances to $v+1$, with task $t$ as the fallback. Every contributing head covers the remaining classes, and the router aggregates scores over the remaining classes without calibration. With $\bm{W}$ alone, the sequence recovers RanPAC's task prediction. Within-task classification then uses \Cref{eq:ranpac_pred} with the features already computed for $\hat{t}$.

\subsection{Gate}\label{sub_sec:gate}
The gate selects which images require sequential routing. For each task $u$, let $s_u(\bm{x})=\max_{c\in\mathcal{C}_u}[\varphi(\bm{x})\,\bm{W}]_c$. The task margin $\delta(\bm{x})$ is the difference between the two largest task scores. The gate threshold $\kappa_t$ is the 30th percentile of the margins on session $t$'s training images. The gate retains only $\kappa_t$ for the session.

An image with $\delta(\bm{x})\geq\kappa_t$ retains RanPAC's task $\hat{t}=\tau(\hat{c})$. Images below the threshold use \Cref{eq:seq_route}. The default quantile was fixed before evaluation. \Cref{sub_sec:cost_exp} reports sensitivity to the quantile.

\begin{algorithm}[!ht]
    \caption{Training with Router Views in the RanPAC host. Training images are discarded after each session, and \Cref{app:exp_details} gives the hyperparameters.}\label{alg:algo_train}
    \small
    \begin{algorithmic}[1]
    \REQUIRE backbone $f_{\bm{\theta}}$, frozen after RanPAC's first session; tasks $\{\mathcal{D}_t\}_{t=1}^{\mathcal{T}}$ with classes $\{\mathcal{C}_t\}_{t=1}^{\mathcal{T}}$; module form of \Cref{eq:forms}
    \ENSURE RanPAC head $\bm{W}$; modules $\mathcal{U}_t$ and heads $\bm{W}_t$; view heads $\bm{V}_t$; thresholds $\kappa_t$
    \FOR{task $t = 1,\dots,\mathcal{T}$}
        \STATE Add $\varphi(\mathcal{D}_t)$ to RanPAC's ridge statistics and refit $\bm{W}$ \COMMENT{routes}
        \STATE $\kappa_t\gets$ 30\% quantile of $\delta(\bm{x})$ over $\bm{x}\in\mathcal{D}_t$ \COMMENT{gate}
        \STATE Train $\mathcal{U}_t$ on $\mathcal{D}_t$ over $\mathcal{C}_t$, then freeze $\mathcal{U}_t$
        \STATE Fit the ridge head $\bm{W}_t$ on $\varphi(\mathcal{D}_t;\mathcal{U}_t)$ over $\mathcal{C}_t$
        \FOR{view $j = 1,\dots,t$}
            \STATE Add $\varphi_j(\mathcal{D}_t)$ of \Cref{eq:view_feat} to $\bm{G}_j,\bm{Q}_j$; $\bm{V}_j\gets(\bm{G}_j+\lambda\bm{I})^{-1}\bm{Q}_j$
        \ENDFOR
    \ENDFOR
    \end{algorithmic}
\end{algorithm}

\begin{algorithm}[!ht]
    \caption{Test time with Router Views after session $t$, one image at a time.}\label{alg:algo_test}
    \small
    \begin{algorithmic}[1]
    \REQUIRE outputs of \Cref{alg:algo_train} after session $t$; test image $\bm{x}$
    \ENSURE prediction $\hat{y}$
    \STATE $\hat{t}\gets\tau(\hat{c})$, $\hat{c}=\arg\max_{c}\,[\varphi(\bm{x})\,\bm{W}]_c$ \COMMENT{RanPAC's task}
    \IF{$t>1$ and $\delta(\bm{x})<\kappa_t$}
        \STATE $\hat{t}\gets t$ \COMMENT{the gate sends $\bm{x}$ to the views}
        \FOR{step $v = 1,\dots,t-1$}
            \IF{$\tau(\hat{c}_v)=v$ for $\hat{c}_v$ of \Cref{eq:seq_route}}
                \STATE $\hat{t}\gets v$; \textbf{break}
            \ENDIF
        \ENDFOR
    \ENDIF
    \STATE \textbf{return} $\hat{y}=\arg\max_{c\in\mathcal{C}_{\hat{t}}}\,\big[\varphi(\bm{x};\mathcal{U}_{\hat{t}})\,\bm{W}_{\hat{t}}\big]_c$ \COMMENT{\Cref{eq:ranpac_pred}}
    \end{algorithmic}
\end{algorithm}

\begin{table*}[!ht]
\begin{center}
\newcommand*{\sd}[1]{{\scriptsize$\pm$#1}}
\caption{\small \textbf{Final-session ACC and Forget with ViT-B/16.} Mean $\pm$ standard deviation over three class orders. Shading marks the default and bold marks the best mean per column. Trainable parameters are listed as shared $+$ per task. $^{\ast}$ Reproduced per image. $^{\ddagger}$ SSF uses 0.22M on ImageNet-R and ImageNet-A.}
\label{tab:main_cil_time}
{
\setlength{\tabcolsep}{3pt}
\resizebox{0.99\textwidth}{!}{
\begin{tabular}{l c c *{5}{r!{\,/\,}l}}
\toprule
\multicolumn{1}{c}{\textbf{Method}} & \textbf{\#Tr.Params. ($\downarrow$)} & \textbf{Task ID} & \multicolumn{2}{c}{\textbf{10-Split-CIFAR100}} & \multicolumn{2}{c}{\textbf{10-Split-ImageNet-R}} & \multicolumn{2}{c}{\textbf{10-Split-ImageNet-A}} & \multicolumn{2}{c}{\textbf{VTAB}} & \multicolumn{2}{c}{\textbf{10-Split-OmniBenchmark}} \\
\cmidrule(lr){4-5}\cmidrule(lr){6-7}\cmidrule(lr){8-9}\cmidrule(lr){10-11}\cmidrule(lr){12-13}
 & & & \multicolumn{2}{c}{\textbf{ACC ($\uparrow$) / Forget ($\downarrow$)}} & \multicolumn{2}{c}{\textbf{ACC ($\uparrow$) / Forget ($\downarrow$)}} & \multicolumn{2}{c}{\textbf{ACC ($\uparrow$) / Forget ($\downarrow$)}} & \multicolumn{2}{c}{\textbf{ACC ($\uparrow$) / Forget ($\downarrow$)}} & \multicolumn{2}{c}{\textbf{ACC ($\uparrow$) / Forget ($\downarrow$)}} \\
\midrule

L2P$^{\ast}$~\cite{wang2022learning} & 0.05M & Prompt ID & 84.32\sd{0.78} & 8.07\sd{1.43} & 71.41\sd{1.04} & 4.72\sd{0.64} & 41.75\sd{4.01} & \best{6.34}\sd{2.89} & 80.43\sd{1.84} & 9.35\sd{3.01} & 65.61\sd{1.32} & 14.93\sd{1.35}  \\
DualPrompt$^{\ast}$~\cite{wang2022dualprompt} & 0.02M +0.02M & Prompt ID & 84.07\sd{0.32} & 4.38\sd{0.46} & 67.13\sd{0.82} & 4.72\sd{0.75} & 44.68\sd{3.61} & 9.55\sd{3.52} & 84.12\sd{1.34} & 6.53\sd{2.88} & 67.41\sd{1.10} & 9.17\sd{1.16} \\
CODA-Prompt$^{\ast}$~\cite{Smith_2023_CVPR} & 0.38--0.77M & None & 86.74\sd{0.27} & 4.11\sd{0.48} & 73.62\sd{1.52} & 5.84\sd{0.19} & 49.47\sd{2.29} & 9.32\sd{2.49} & 86.44\sd{0.41} & 4.17\sd{1.60} & 69.16\sd{0.48} & 8.11\sd{1.46} \\
S-Prompt$^{\ast}$ & 0.15M & KNN & 78.11\sd{0.31} & 9.90\sd{0.57} & 63.46\sd{1.50} & 10.24\sd{1.73} & 40.28\sd{4.12} & 10.09\sd{4.93} & 85.42\sd{0.76} & 4.88\sd{0.82} & 65.62\sd{0.19} & 10.99\sd{2.33} \\
HiDe-Prompt$^{\ast}$ & 2.36M +0.04--0.15M & TII & 86.82\sd{0.01} & 5.30\sd{0.34} & 72.34\sd{0.38} & 6.30\sd{0.85} & 51.95\sd{4.45} & 8.64\sd{2.59} & 92.04\sd{0.73} & \best{0.43}\sd{0.30} & 79.18\sd{0.44} & 6.71\sd{1.16}  \\
NoRGa$^{\ast}$ & 2.36M +0.04--0.15M & TII & 85.17\sd{0.35} & 5.87\sd{0.15} & 72.11\sd{0.28} & 6.58\sd{1.08} & 50.75\sd{4.13} & 8.53\sd{3.22} & 92.41\sd{0.10} & 0.44\sd{0.12} & 79.00\sd{0.27} & 6.72\sd{0.92} \\
\midrule

RanPAC$^{\ast}$ & 1.20M$^{\ddagger}$ & None & 92.04\sd{0.22} & 3.15\sd{0.13} & 77.29\sd{0.92} & 4.55\sd{0.98} & 59.03\sd{4.53} & 8.08\sd{2.96} & 91.88\sd{0.73} & 1.62\sd{1.15} & 79.51\sd{0.29} & 7.06\sd{0.59} \\
RanPAC + mask additive & 1.20M$^{\ddagger}$ +7.08M & RanPAC & 92.11\sd{0.12} & 3.22\sd{0.11} & 78.06\sd{0.64} & 4.94\sd{1.05} & 59.34\sd{4.04} & 8.90\sd{2.91} & 92.52\sd{0.44} & 1.57\sd{1.21} & 80.28\sd{0.56} & 7.10\sd{0.71} \\
RanPAC + mask product & 1.20M$^{\ddagger}$ +7.08M & RanPAC & 92.11\sd{0.16} & 3.23\sd{0.13} & 78.04\sd{0.68} & 4.84\sd{1.06} & 59.10\sd{4.29} & 8.78\sd{2.60} & 92.50\sd{0.48} & 1.60\sd{1.24} & 80.49\sd{0.73} & 7.25\sd{0.63} \\
RanPAC + LoRA, $r=8$ & 1.20M$^{\ddagger}$ +0.15M & RanPAC & 92.09\sd{0.10} & 3.22\sd{0.13} & 77.80\sd{0.64} & 4.84\sd{1.01} & 59.59\sd{4.15} & 8.98\sd{2.68} & 92.43\sd{0.69} & 1.59\sd{1.20} & 80.21\sd{0.57} & 7.06\sd{0.61} \\
\midrule

RanPAC + mask additive, Router Views & 1.20M$^{\ddagger}$ +7.08M & RanPAC + views & 92.25\sd{0.22} & \best{2.81}\sd{0.09} & 79.12\sd{0.25} & \best{2.98}\sd{0.49} & 58.87\sd{6.18} & 6.35\sd{1.07} & \best{93.66}\sd{0.19} & 0.75\sd{0.54} & 81.28\sd{0.87} & \best{6.43}\sd{1.12}  \\
RanPAC + mask product, Router Views & 1.20M$^{\ddagger}$ +7.08M & RanPAC + views & 92.30\sd{0.09} & 3.07\sd{0.13} & \best{79.72}\sd{0.26} & 3.83\sd{0.60} & 60.43\sd{4.54} & 8.12\sd{2.00} & 93.20\sd{0.26} & 1.06\sd{0.79} & \best{81.47}\sd{0.77} & 6.76\sd{0.99}  \\
\rowcolor{gg} RanPAC + LoRA, $r=8$, Router Views & 1.20M$^{\ddagger}$ +0.15M & RanPAC + views & \best{92.53}\sd{0.07} & 2.99\sd{0.09} & 79.45\sd{0.42} & 3.86\sd{0.61} & \best{61.07}\sd{4.03} & 7.49\sd{2.08} & 93.34\sd{0.42} & 0.95\sd{0.69} & 81.28\sd{0.51} & 6.61\sd{0.89}  \\
\bottomrule
\end{tabular}}}
\end{center}
\end{table*}

\subsection{Parameter and Inference Cost}\label{sub_sec:cost}
LoRA of rank 8 stores 0.15M entries per task, 1.47M for ten tasks, and the mask additive or the mask product 7.08M per task, 70.8M for ten tasks, approximately $0.8\times$ the 86M backbone. RanPAC's first-session module, 1.20M for the adapter or 0.22M for SSF, is trained once. A router view adds a head $\bm{V}_j$ of $M|\mathcal{C}_{\geq j}|$ entries, 5.4M in all for 10-Split-CIFAR100 with $M=10{,}000$, and the view projection is regenerated from a seed. During training, each view maintains a Gram matrix $\bm{G}_j$ of $M^2$ entries until the last session, 400\,MB in 32-bit precision, nine more than RanPAC's one for ten tasks.

On the ViT-B/16 adapter host, RanPAC's initial forward pass costs approximately 17.8 billion FLOPs (GFLOPs) and outputs $\hat{c}$ and $\delta(\bm{x})$. Each evaluation of $\mathcal{L}_m$ reuses the cached L[9] features and costs approximately 4.4 GFLOPs, or 25\% of the initial pass. The projections and ridge heads add less than 0.02 GFLOPs. Sequential routing to task $k$ evaluates modules 1 through $k$, for approximately $4.4k$ additional GFLOPs. The final module's features also serve within-task classification.

In the natural order of 10-Split-CIFAR100, the mean selected task index without the gate is 5.51, for 2.37 times RanPAC's FLOPs. With the gate, 69\% of images retain RanPAC's task and require one evaluation of $\mathcal{L}_m$. The mean is 2.42 block evaluations and 28.5 GFLOPs per image, or 1.60 times RanPAC. Across the five benchmarks in \Cref{tab:main_cil_time}, the gated cost ranges from 1.63 to 1.94 times RanPAC. On a shared NVIDIA A100 graphics processing unit (GPU), natural-order 10-Split-CIFAR100 evaluation takes 50.5 seconds for RanPAC and 88.2 seconds for gated Router Views, a factor of 1.75. During training, each image from task $u$ passes through $u$ modules in evaluation mode. The gate requires one quantile estimate per session.

\subsection{What the Design Guarantees}\label{sub_sec:guarantee}
For a test image assigned to task $t$, the predicted class remains invariant after session $t$, given that the backbone, $\mathcal{U}_t$, and $\bm{W}_t$ remain fixed. Thus, later changes in CIL accuracy arise from changes in TR. The gate preserves RanPAC's task assignment whenever $\delta(\bm{x})\geq\kappa_t$.

\section{Experiments}\label{sec:exp}
The main experiments compare Router Views with RanPAC and the prompt and adapter baselines. Ablations isolate within-task adaptation and routing, compare module forms, and measure the accuracy--cost trade-off. Additional experiments test transfer to NoRGa and vary the backbone and task count.

\begin{figure*}[!t]
    \centering
    \begin{minipage}[b]{0.44\textwidth}
        \centering
        \includegraphics[width=\linewidth]{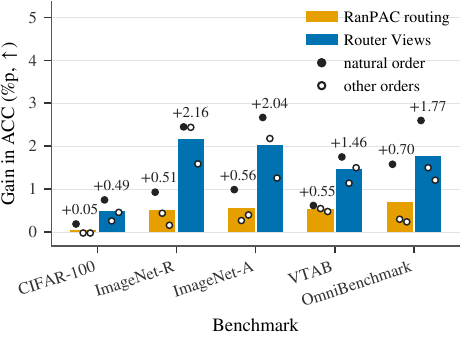}\\[1pt]
        \small (a) LoRA's gain over RanPAC
    \end{minipage}\hspace{12pt}%
    \begin{minipage}[b]{0.44\textwidth}
        \centering
        \includegraphics[width=\linewidth]{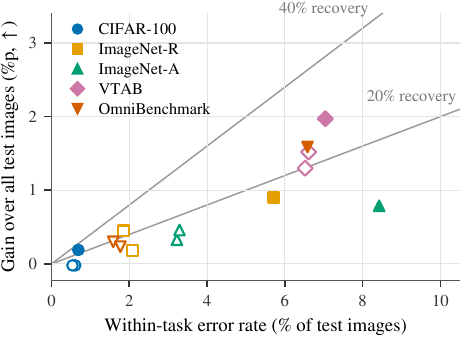}\\[1pt]
        \small (b) Accuracy gain versus within-task error rate
    \end{minipage}
    \caption{\small \textbf{LoRA accuracy gains over RanPAC.} (a) ACC gains with fixed routing or Router Views; bars average three orders. (b) Gain over all test images with fixed routing versus RanPAC's within-task error rate, the share of test images with the correct task and wrong class; gray lines mark gains that recover 20\% and 40\% of these errors. Filled markers denote the natural order in both panels.}
    \label{fig:table1_summary}
    \vspace{-0.1in}
\end{figure*}

\subsection{Experimental Settings}

\noindent
\textbf{Datasets.} The five benchmarks are 10-Split-CIFAR100~\citep{krizhevsky2009learning} with 100 classes, 10-Split-ImageNet-R~\citep{hendrycks2021many} with 200 classes, 10-Split-ImageNet-A~\citep{hendrycks2021natural} with 200 classes, VTAB~\cite{zhai2019large} with five ten-class domains, and 10-Split-OmniBenchmark~\cite{zhang2022benchmarking} with 300 classes. The remaining text abbreviates the benchmarks as CIFAR-100, ImageNet-R, ImageNet-A, VTAB, and OmniBenchmark. VTAB uses one task per domain. \Cref{app:exp_details} lists the class orders, splits, and seeds.

\noindent
\textbf{Evaluation protocol.} Evaluation processes each test image independently without a task label. The main results use each session's model and gate to evaluate all tasks seen thus far. ACC is the mean per-task accuracy after the final session. Forget follows the average forgetting metric of L2P and DualPrompt~\cite{wang2022learning,wang2022dualprompt}. Task-ID accuracy is the fraction of test images assigned to the true task. TIL accuracy measures classification with the true task supplied.

\noindent
\textbf{Backbones and statistics.} The main comparisons use ViT-B/16 with SSF~\cite{lian2022scaling} and ImageNet-1k fine-tuning (IN-1k) for ImageNet-R and ImageNet-A, and AdaptFormer~\cite{chen2022adaptformer} with ImageNet-21k pre-training (IN-21k) elsewhere. RanPAC uses the published hyperparameters. The routing and cost ablations use the adapter host, and the ImageNet-R backbone comparison includes both hosts.

Main results and routing and cost ablations average three class orders per benchmark. \Cref{tab:main_cil_time} also reports sample standard deviations. Two-sided tests use $\alpha=0.05$ and Holm correction within each comparison family. Cross-benchmark tests average paired differences within benchmarks and enumerate $2^5$ sign flips. Within each benchmark, 10,000 class-stratified bootstrap replicates resample each test image jointly across methods and orders and recompute task-macro ACC per order. Single-order adapter comparisons stratify by task. NoRGa transfer reports pointwise 95\% intervals conditional on the evaluated orders, \Cref{sub_sec:norga_transfer}.

\noindent
\textbf{Modules.} LoRA of rank 8, the mask additive, and the mask product act on the query, key, value, and output projections of L[10,11,12] and are trained with the same recipe, \Cref{app:exp_details}. The respective learning rates, $3\times10^{-4}$, $3\times10^{-5}$, and $3\times10^{-3}$, were chosen on held-out training images of ImageNet-R alone. Each module form uses a task-specific classifier and routes with frozen updates of the same form.

\noindent
\textbf{Baselines.} The prompt comparison evaluates L2P~\citep{wang2022learning}, DualPrompt~\citep{wang2022dualprompt}, CODA-Prompt~\cite{Smith_2023_CVPR}, S-Prompt~\cite{wang2022s}, HiDe-Prompt~\cite{wang2023HiDe}, and NoRGa~\cite{le2025NoRGa} across three class orders. The comparison uses published configurations and LAMDA-PILOT~\cite{sun2025pilot} or the NoRGa code. The released test code can use prompts selected from other images in the same single-task batch, except in CODA-Prompt. All six methods are evaluated per image, \Cref{app:exp_details}.

The adapter baselines are EASE~\cite{zhou2024expandable}, MOS~\cite{sun2025mos}, and TUNA~\cite{wang2025integrating}. The adapter comparison uses official code and configurations with matched splits, class orders, and pre-trained weights, \Cref{sub_sec:p3}. RanPAC~\citep{mcdonnell2023ranpac} serves as the analytic baseline and primary host. Asterisks mark reproductions using public code under the study splits and class orders.

In the Task ID column of \Cref{tab:main_cil_time}, \emph{Prompt ID} denotes key matching in L2P and DualPrompt, \emph{KNN} denotes S-Prompt's nearest-neighbor search over domain centroids, and \emph{TII} denotes task-identity inference in HiDe-Prompt and NoRGa. \emph{None} denotes no explicit task selection. \emph{RanPAC} selects the task of the predicted class, and \emph{RanPAC + views} uses the gated selector of \Cref{eq:seq_route}.

\subsection{Main Results}\label{sub_sec:main}
\noindent
\textbf{Router Views.} Across three class orders, rank-8 LoRA Router Views improve RanPAC's ACC on all five benchmarks, by 0.49 points on CIFAR-100 and by 1.46 to 2.16 points elsewhere, \Cref{tab:main_cil_time}. The largest gain is on ImageNet-R, from 77.29\% to 79.45\%. Forget decreases by 0.16 points on CIFAR-100 to 0.69 on ImageNet-R. Neither metric reaches significance in the cross-benchmark sign-flip tests, with a Holm-adjusted $p=0.125$ for both. The paired image bootstrap supports an ACC gain within each benchmark, with a Holm-adjusted $p\leq0.001$. \Cref{app:exp_details} reports the confidence intervals. On RanPAC's published host, the views improve ACC in all six ImageNet-R and ImageNet-A runs, meeting the prespecified criterion with mean gains of 2.16 and 2.04 points.

The first ablation adds LoRA under fixed RanPAC routing, \Cref{fig:table1_summary}(a). Mean ACC improves by 0.05 to 0.70 points across benchmarks. The three CIFAR-100 gains are $+0.19$, $-0.02$, and $-0.02$ points, and Forget increases on three benchmarks by up to 0.90 points on ImageNet-A. Keeping the same LoRA classifiers and using Router Views for task assignment adds a further 1.11 ACC points on average, the gap between the Router Views and RanPAC routing bars in \Cref{fig:table1_summary}(a). \Cref{sub_sec:why} examines the sources of the routing gain.
\begin{table*}[!t]
\begin{center}
\setlength{\tabcolsep}{3pt}
\caption{\small \textbf{Adapter comparison in the seed-1993 class order.} Final-session ACC and Forget with per-image inference. Bold marks the best value per column and $^{\ast}$ marks runs using the official code, \Cref{app:exp_details}.}
\label{tab:p3}
\resizebox{0.99\textwidth}{!}{
\begin{tabular}{l l *{5}{r r}}
\toprule
\multicolumn{1}{c}{\textbf{Method}} & \multicolumn{1}{c}{\textbf{Task ID}} & \multicolumn{2}{c}{\textbf{10-Split-CIFAR100}} & \multicolumn{2}{c}{\textbf{10-Split-ImageNet-R}} & \multicolumn{2}{c}{\textbf{10-Split-ImageNet-A}} & \multicolumn{2}{c}{\textbf{VTAB}} & \multicolumn{2}{c}{\textbf{10-Split-OmniBenchmark}} \\
\cmidrule(lr){3-4}\cmidrule(lr){5-6}\cmidrule(lr){7-8}\cmidrule(lr){9-10}\cmidrule(lr){11-12}
 & & ACC ($\uparrow$) & Forget ($\downarrow$) & ACC ($\uparrow$) & Forget ($\downarrow$) & ACC ($\uparrow$) & Forget ($\downarrow$) & ACC ($\uparrow$) & Forget ($\downarrow$) & ACC ($\uparrow$) & Forget ($\downarrow$) \\
\midrule
EASE$^{\ast}$~\cite{zhou2024expandable} & All adapters & 87.57 & 6.12 & 76.75 & 7.21 & 58.64 & 11.89 & 92.33 & 0.62 & 74.83 & 7.33 \\
MOS$^{\ast}$~\cite{sun2025mos} & Self-refined & 91.72 & 3.07 & 78.19 & 5.10 & 59.86 & 9.81 & 92.76 & 0.54 & 80.17 & \best{7.03} \\
TUNA$^{\ast}$~\cite{wang2025integrating} & Entropy & 91.79 & 3.16 & 79.87 & 7.04 & \best{66.27} & 11.41 & \best{93.68} & \best{0.18} & 76.52 & 9.17 \\
\midrule
RanPAC$^{\ast}$~\cite{mcdonnell2023ranpac} & None & 92.13 & 3.10 & 78.35 & 4.30 & 61.51 & 9.33 & 91.86 & 0.82 & 79.83 & 7.33 \\
RanPAC + mask product, Router Views & RanPAC + views & 92.27 & 3.18 & \best{80.02} & 3.82 & 63.08 & 9.53 & 93.04 & 0.53 & \best{81.15} & 7.50 \\
\rowcolor{gg} RanPAC + LoRA, $r=8$, Router Views & RanPAC + views & \best{92.59} & \best{2.91} & 79.94 & \best{3.58} & 62.77 & \best{8.51} & 93.36 & 0.38 & 81.04 & 7.16 \\
\bottomrule
\end{tabular}}
\end{center}
\vspace{-0.1in}
\end{table*}

\noindent
\textbf{Prompt-based methods.} The protocol comparison evaluates the same checkpoints with the released batch evaluation and with per-image inference. On CIFAR-100 and ImageNet-R, NoRGa drops from 94.71\% and 74.60\% to 86.39\% and 67.99\%, decreases of 8.32 and 6.61 points. HiDe-Prompt drops from 94.57\% and 75.08\% to 87.18\% and 69.19\%, decreases of 7.39 and 5.89 points. On CIFAR-100, S-Prompt drops from 87.27\% to 84.70\%, a decrease of 2.57 points. S-Prompt task-ID accuracy falls from 100\% to 57.96\%. Each checkpoint is evaluated in the original class order.

RanPAC's mean ACC is 92.04\% on CIFAR-100 and 77.29\% on ImageNet-R. RanPAC exceeds the per-image checkpoint results by 4.86 to 7.34 points on CIFAR-100 and by 8.10 and 9.30 points on ImageNet-R. Across three class orders, the accuracy of HiDe-Prompt and NoRGa decreases by 1.64 to 8.65 points under per-image evaluation on the four benchmarks other than VTAB, where the decrease does not exceed 0.32 points.

The matched comparison uses independent per-image inference across the same three class orders and a prespecified 0.5-point mean ACC margin. LoRA Router Views consistently exceed the six prompt baselines across class orders. Mean gains range from 0.93 points over NoRGa on VTAB to 20.79 over S-Prompt on ImageNet-A. RanPAC exceeds the margin in 27 of 30 comparisons and improves ACC consistently across class orders for the 27 comparisons above the margin. Relative to HiDe-Prompt, RanPAC is 0.16 points lower on VTAB and 0.33 higher on OmniBenchmark, with higher ACC in one and two orders, respectively. On VTAB, RanPAC trails NoRGa by 0.53 points, 91.88\% versus 92.41\%, and has higher ACC in one order. No prompt comparison reaches cross-benchmark significance, with a Holm-adjusted $p=0.375$ for each comparison with LoRA Router Views or RanPAC.

\noindent
\textbf{Adapter-based methods.}\label{sub_sec:p3} The adapter comparisons use the single class order of seed 1993. \Cref{tab:p3} compares EASE, MOS, and TUNA against the corresponding runs in \Cref{tab:main_cil_time}, with shared test splits and per-image evaluation. \Cref{app:exp_details} gives the benchmark configurations. Directional conclusions require a 0.5-point ACC margin and bootstrap significance after Holm correction across 15 comparisons.

LoRA views outperform EASE on all five benchmarks by 1.03 to 6.21 points and MOS on four by 0.87 to 2.91 points. The 0.60-point gain over MOS on VTAB is not significant, with $p=0.18$. Against TUNA, LoRA views improve ACC by 0.80 points on CIFAR-100 and 4.52 on OmniBenchmark. Differences of $+0.07$ and $-0.32$ points on ImageNet-R and VTAB fall within the comparison margin. On ImageNet-A, TUNA leads by 3.50 points, 66.27\% versus 62.77\%. All directional conclusions satisfy $p\leq0.048$. LoRA views outperform the three baselines on CIFAR-100 and OmniBenchmark.

\subsection{Routing Ablations}\label{sub_sec:why}
\begin{table}[!t]
\begin{center}
\caption{\small \textbf{Predicted versus true task.} ACC with RanPAC's head restricted to the selected task or with task-specific LoRA, averaged over three orders on the IN-21k adapter host. Bold marks the largest gain per block and $^{\ast}$ marks the RanPAC reproduction.}
\label{tab:main_app_cil}
\setlength{\tabcolsep}{3pt}
\resizebox{0.99\columnwidth}{!}{
\begin{tabular}{l r r r r r}
\toprule
\textbf{Method} & \textbf{CIFAR100} & \textbf{ImageNet-R} & \textbf{ImageNet-A} & \textbf{VTAB} & \textbf{Omni} \\
\midrule
\multicolumn{6}{l}{\itshape ACC ($\uparrow$) in the task of RanPAC's prediction} \\
RanPAC$^{\ast}$ & 92.04 & 75.31 & 50.51 & 91.88 & 79.51 \\
\rowcolor{gg} ~+ LoRA, $r=8$ & 92.09 & 76.28 & 52.12 & 92.43 & 80.21 \\
Gain ($\uparrow$) & $+$0.05 & $+$0.97 & \best{$+$1.61} & $+$0.55 & $+$0.70  \\
\midrule
\multicolumn{6}{l}{\itshape ACC ($\uparrow$) in the true task} \\
RanPAC$^{\ast}$ & 98.48 & 88.09 & 70.45 & 93.56 & 92.50 \\
\rowcolor{gg} ~+ LoRA, $r=8$ & 98.92 & 91.22 & 80.78 & 94.45 & 94.47 \\
Gain ($\uparrow$) & $+$0.44 & $+$3.13 & \best{$+$10.33} & $+$0.89 & $+$1.97  \\
\bottomrule
\end{tabular}}
\end{center}
\vspace{-0.1in}
\end{table}

\begin{table*}[!t]
\begin{center}
\setlength{\tabcolsep}{3pt}
\caption{\small \textbf{Router ablation with fixed LoRA classifiers.} Task-ID accuracy and ACC average three orders on the IN-21k adapter host using unrounded per-task values. Bold marks the best prediction-based router per column.}
\label{tab:router_views}
\resizebox{0.99\textwidth}{!}{
\begin{tabular}{l *{6}{r r}}
\toprule
\multicolumn{1}{c}{\textbf{Router}} & \multicolumn{2}{c}{\textbf{10-Split-CIFAR100}} & \multicolumn{2}{c}{\textbf{10-Split-ImageNet-R}} & \multicolumn{2}{c}{\textbf{10-Split-ImageNet-A}} & \multicolumn{2}{c}{\textbf{VTAB}} & \multicolumn{2}{c}{\textbf{10-Split-OmniBenchmark}} & \multicolumn{2}{c}{\textbf{Mean}} \\
\cmidrule(lr){2-3}\cmidrule(lr){4-5}\cmidrule(lr){6-7}\cmidrule(lr){8-9}\cmidrule(lr){10-11}\cmidrule(lr){12-13}
 & \makecell[b]{Task-ID\\acc.\ ($\uparrow$)} & ACC ($\uparrow$) & \makecell[b]{Task-ID\\acc.\ ($\uparrow$)} & ACC ($\uparrow$) & \makecell[b]{Task-ID\\acc.\ ($\uparrow$)} & ACC ($\uparrow$) & \makecell[b]{Task-ID\\acc.\ ($\uparrow$)} & ACC ($\uparrow$) & \makecell[b]{Task-ID\\acc.\ ($\uparrow$)} & ACC ($\uparrow$) & \makecell[b]{Task-ID\\acc.\ ($\uparrow$)} & ACC ($\uparrow$) \\
\midrule
RanPAC & 92.65 & 92.09 & 79.37 & 76.28 & 59.86 & 52.13 & 99.01 & 92.43 & 82.82 & 80.21 & 82.74 & 78.63 \\
~+ $\mathcal{T}-1$ heads with other $\bm{W}_{\mathrm{rp}}$ & 92.72 & 92.13 & 79.45 & 76.37 & 62.32 & 54.59 & 99.21 & 92.96 & 83.09 & 80.40 & 83.36 & 79.29 \\
~+ views without a module, own $\bm{W}_{\mathrm{rp}}^{(j)}$ & 92.74 & 92.15 & 79.68 & 76.49 & 61.64 & 54.01 & 99.17 & 92.83 & 83.12 & 80.46 & 83.27 & 79.19 \\
~+ task~1's LoRA, two views & 92.73 & 92.16 & 80.88 & 77.66 & 63.38 & 55.27 & 99.28 & 93.04 & 83.27 & 80.62 & 83.91 & 79.75 \\
~+ LoRA views, RanPAC's $\bm{W}_{\mathrm{rp}}$ & 92.99 & 92.42 & 81.78 & 78.60 & 65.83 & 57.42 & 99.37 & 93.26 & 83.89 & 81.19 & 84.77 & 80.58 \\
~+ LoRA views, own $\bm{W}_{\mathrm{rp}}^{(j)}$ & \best{93.09} & \best{92.53} & \best{81.87} & \best{78.75} & \best{66.58} & \best{58.52} & \best{99.40} & \best{93.34} & \best{83.98} & \best{81.28} & \best{84.98} & \best{80.88}  \\
\rowcolor{gg} ~~~+ \textbf{gate}, $\kappa_t$ at $q=0.3$ & \best{93.09} & \best{92.53} & \best{81.87} & \best{78.75} & \best{66.58} & \best{58.52} & \best{99.40} & \best{93.34} & 83.97 & \best{81.28} & \best{84.98} & \best{80.88}  \\
\midrule
Max score over the per-task heads & 85.69 & 85.51 & 77.96 & 75.92 & 58.57 & 53.80 & 96.30 & 91.64 & 72.60 & 71.66 & 78.22 & 75.71 \\
~~standardized, held-out statistics & 85.64 & 85.43 & 77.95 & 75.97 & 54.55 & 51.19 & 91.05 & 89.20 & 71.59 & 70.65 & 76.16 & 74.49 \\
~~entropy as in TUNA, held-out statistics & 75.92 & 75.83 & 77.99 & 75.78 & 56.55 & 51.14 & 96.39 & 90.63 & 67.20 & 66.28 & 74.81 & 71.93 \\
True task & 100.00 & 98.92 & 100.00 & 91.22 & 100.00 & 80.78 & 100.00 & 94.45 & 100.00 & 94.47 & 100.00 & 91.97 \\
\bottomrule
\end{tabular}}
\end{center}
\vspace{-0.1in}
\end{table*}

The ablations isolate three design choices of Router Views: the adapted features of the frozen modules, aggregation over shared class sets, and freezing each module after training on the corresponding task. \Cref{sub_sec:forms,sub_sec:cost_exp} examine the module form and the gate.

\noindent
\textbf{Effect of TR on classification accuracy.} To quantify the extent to which the router constrains within-task adaptation, \Cref{tab:main_app_cil} replaces predicted tasks with true task labels on the adapter host. LoRA improves ACC over RanPAC by 0.44 to 10.33 points with true task labels and by 0.05 to 1.61 points under RanPAC routing.

RanPAC's within-task error rate is the percentage of all test images with a correct task assignment and a wrong class prediction. On CIFAR-100, the rate is 0.54 to 0.69\%. With routing fixed, LoRA recovers 9 to 28\% of these within-task errors in the runs outside CIFAR-100, \Cref{fig:table1_summary}(b). Router Views target this bound: with the same LoRA classifiers, mean task-ID accuracy rises from 82.74\% to 84.98\%, \Cref{tab:router_views}.

In the eight shuffled orders of CIFAR-100, ImageNet-R, ImageNet-A, and OmniBenchmark, within-task error rates are 0.75 to 1.03 times the random-partition estimate, the overall error rate times $(k-1)/(C-1)$ for $C$ classes in tasks of size $k$. Natural orders group related classes and reach 2.4 to 3.3 times on ImageNet-R, ImageNet-A, and OmniBenchmark, where fixed-routing ACC gains are $+0.93$, $+0.99$, and $+1.58$ points, versus $+0.16$ to $+0.44$ under shuffled orders.

\noindent
\textbf{Adapted features of frozen modules.} \Cref{tab:router_views} holds the LoRA classifier fixed and varies the router. Relative to the 78.63\% mean ACC of RanPAC routing, ensembling heads with different random projections adds 0.66 points. Applying sequential routing without task modules adds 0.56 points. A single view from task 1 adds 1.12 points. Using all LoRA views adds 1.95 points with RanPAC's shared projection and 2.25 with independent projections. The LoRA views exceed views without a module by 1.69 points; the adapted features of the frozen modules, rather than additional heads or projections, therefore account for most of the gain. LoRA views with independent projections achieve higher mean ACC than the RanPAC ensemble on all five benchmarks. Task-ID accuracy with the views increases by 0.39 points on VTAB to 6.72 on ImageNet-A.

\begin{figure}[!b]
\centering
\includegraphics[width=0.96\columnwidth]{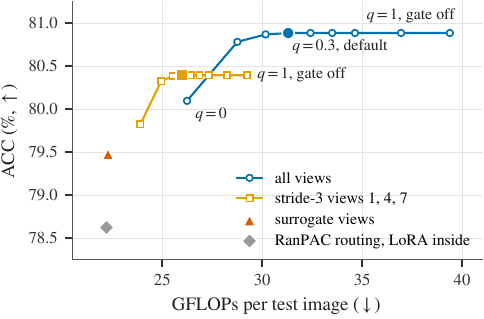}
\caption{\small \textbf{Accuracy and inference cost.} ACC versus GFLOPs per image for LoRA on the IN-21k adapter host, averaged over 15 runs. Curves sweep the gate quantile $q$, and the stride-3 subset evaluates views 1, 4, and 7.}
\label{fig:router_cost}
\end{figure}

\textbf{Aggregation over shared classes.} Router Views aggregate heads with shared class coverage. Direct comparison of within-task heads reduces mean ACC relative to RanPAC routing by 2.92 points for the maximum score, 4.14 for scores standardized on held-out data, and 6.70 for entropy, the criterion used by TUNA~\cite{wang2025integrating}. With the same modules, aggregation over shared class sets thus turns a loss of 2.92 to 6.70 points into a gain of 2.25 points without score calibration. Gated Router Views achieve higher ACC than the three alternatives in 15 of 15 runs for LoRA, mask product, and mask additive.

\noindent
\textbf{Freezing the modules.} Updating a single mask product at each session reduces mean task-ID accuracy by 7.28 points. The accumulated statistics for earlier classes become inconsistent with the updated feature representations. Freezing each module after training on the corresponding task therefore keeps the accumulated statistics valid. Reconstructing RanPAC's statistics from class Gaussians reduces ACC by 0.73 points even in the absence of drift. Gradient projection as in GPM~\cite{Saha2021} and PGP~\cite{qiao2024prompt} leaves only approximately 3\% of the input energy of a new task on the four single-domain benchmarks.

\subsection{Forms of the Per-Task Module}\label{sub_sec:forms}
With RanPAC routing fixed, the three module forms differ by at most 0.49 ACC points, on ImageNet-A, \Cref{tab:main_cil_time}. Averaged over the five benchmarks, the mask additive, the mask product, and LoRA reach 80.46\%, 80.45\%, and 80.42\% ACC, \Cref{tab:forms}; across 15 paired runs, the mask product has higher ACC than the mask additive in 6 runs and higher ACC than LoRA in 10 runs. Benchmark-level sign flips give Holm-adjusted $p=1.00$ for both comparisons. Two runs with identical settings on ImageNet-R already differ by 0.15 points.

With Router Views, LoRA, the mask product, and the mask additive average 81.53\%, 81.42\%, and 81.04\% ACC, respectively, \Cref{tab:forms}. The mask additive falls below RanPAC on ImageNet-A with the published host, 58.87\% versus 59.03\% in \Cref{tab:main_cil_time}. On the adapter host, LoRA averages 80.88\% as in \Cref{tab:router_views}, with the mask additive 0.03 points lower and the mask product 0.50 points lower. LoRA has 0.15M trainable parameters per task versus 7.08M for either mask. Under fixed routing, the experiments show no detectable gain from scaling the gradient by the frozen weights, as the mask product does.

\subsection{Cost of Router Views}\label{sub_sec:cost_exp}
\begin{figure*}[!t]
\centering
\begin{minipage}[b]{0.32\textwidth}
\centering
\includegraphics[width=\linewidth]{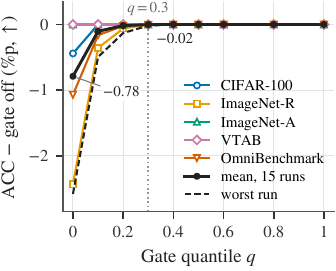}\\[1pt]
\small (a) ACC against gate off
\end{minipage}\hfill
\begin{minipage}[b]{0.32\textwidth}
\centering
\includegraphics[width=\linewidth]{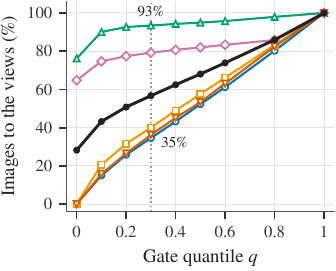}\\[1pt]
\small (b) Test images to the views
\end{minipage}\hfill
\begin{minipage}[b]{0.32\textwidth}
\centering
\includegraphics[width=\linewidth]{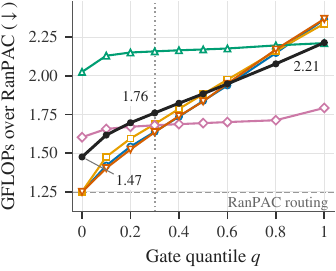}\\[1pt]
\small (c) Cost
\end{minipage}
\caption{\small \textbf{Gate quantile on the IN-21k LoRA host.} (a) ACC change from ungated routing at $q=1$, (b) images sent to views, and (c) cost relative to RanPAC. Solid lines average three orders per benchmark, and the black line averages the 15 runs. Dashed lines show the worst ACC change at each quantile in (a) and the cost of fixed RanPAC routing with LoRA in (c). The dotted line marks $q=0.3$.}
\label{fig:gate_sweep}
\vspace{-0.1in}
\end{figure*}

The routing gains come with extra forward passes through the adapted blocks. \Cref{fig:router_cost} compares inference cost and ACC on the adapter host. Over 15 runs, ungated views, the $q=1$ end of the all-views curve, require 39.4 GFLOPs per test image, 2.21 times the 17.8 GFLOPs of RanPAC's forward pass. At the default $q=0.3$, the gate lowers the average to 31.3 GFLOPs, 1.76 times RanPAC's, with an ACC loss of at most 0.02 points in any run, \Cref{fig:gate_sweep}(a). On the hosts of \Cref{tab:main_cil_time}, which use RanPAC's published SSF host for ImageNet-R and ImageNet-A instead of the adapter host of \Cref{fig:router_cost,fig:gate_sweep}, the gated cost ranges from 1.63 times RanPAC's on OmniBenchmark to 1.94 times on ImageNet-A.

At $q=0.3$, the fraction of test images below the threshold ranges from 35\% on CIFAR-100 to 93\% on ImageNet-A, \Cref{fig:gate_sweep}(b). Lower quantiles reduce cost and first reduce ACC on benchmarks with larger RanPAC margins. At $q=0$, the cost falls to 1.47 times RanPAC's FLOPs, \Cref{fig:gate_sweep}(c), and the views still gain 1.47 ACC points over RanPAC routing, 0.78 points below ungated views, \Cref{fig:gate_sweep}(a). Evaluating a stride-3 subset of views, views 1, 4, and 7, retains 78\% of the 2.25-point gain of the ungated full set, \Cref{fig:router_cost}. Affine feature surrogates retain 38\%.

\subsection{Transfer to NoRGa}\label{sub_sec:norga_transfer}
\begin{figure}[!t]
\centering
\includegraphics[width=\columnwidth]{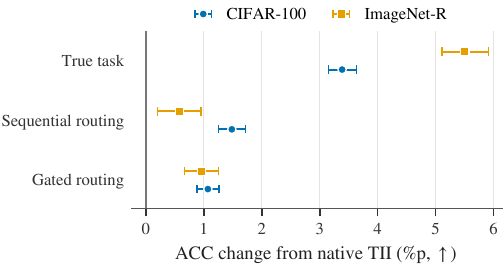}
\caption{\small \textbf{Router Views on NoRGa.} Final-session ACC change from native TII, averaged over three class orders. Error bars show paired 95\% bootstrap intervals with test images resampled jointly across orders and stratified by original class.}
\label{fig:norga_transfer}
\end{figure}

NoRGa~\cite{le2025NoRGa} transfer uses CIFAR-100 and ImageNet-R in three class orders each, six runs in total. Inference uses the corrected key--value layout and fixes the prompts and all-class classifier within each class order. Ridge views use frozen prompt features from the prompt training task onward. The first view scores all classes and later views score the remaining classes. The gate retains native TII when the TII prediction matches the highest-posterior task and the posterior margin is at least $0.5$.

\Cref{fig:norga_transfer} shows that supplying the true task raises ACC by $3.39$ points on CIFAR-100 and $5.50$ on ImageNet-R. Relative to native TII, sequential routing gains $1.48$ and $0.58$ points, respectively, and gated routing gains $1.07$ and $0.96$ points. Both routing variants improve ACC in all six runs, and the paired 95\% confidence intervals exclude zero on both benchmarks. All comparisons use the original training checkpoints; with the prompts and the classifier held fixed, the gains are attributable solely to routing.

\subsection{Backbones and Task Count}\label{sub_sec:backbones}
\begin{figure}[!t]
\centering
\includegraphics[width=\columnwidth]{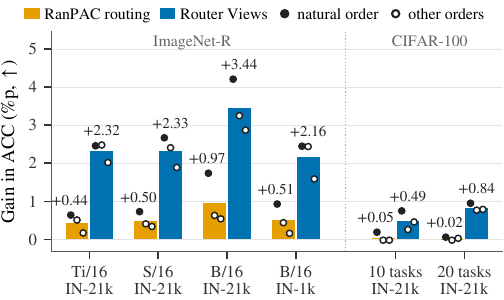}
\caption{\small \textbf{Backbone and task-count ablations.} Final-session ACC gain over RanPAC for rank-8 LoRA with fixed routing or gated views. Bars average three class orders and dots show individual orders, filled for the natural order.}
\label{fig:backbones}
\vspace{-0.1in}
\end{figure}

\Cref{fig:backbones} compares IN-21k ViT-Ti/16 and ViT-S/16 with ViT-B/16 on both hosts, the IN-21k adapter host and the IN-1k published host, using the three ImageNet-R class orders in \Cref{tab:main_cil_time}. The smaller backbones follow the ViT-B/16 adapter recipe. All backbones use blocks L[10,11,12] and the same learning rate and gate. %
Router Views consistently improve ACC over RanPAC across backbones and class orders. The gains are 2.32 points on ViT-Ti/16, from 59.05\% to 61.37\%, and 2.33 on ViT-S/16, from 70.91\% to 73.24\%, with 1.89 to 2.67 points per order. ViT-B/16 gains 3.44 points on the IN-21k adapter host and 2.16 on the IN-1k published host. Holm-adjusted $p\leq0.0008$ for each of the three adapter-host gains. The published-host result is the ImageNet-R test in \Cref{sub_sec:main}, with $p\leq0.001$. With routing fixed, LoRA adds 0.44 to 0.97 points across the ImageNet-R backbones, from ViT-Ti/16 to ViT-B/16 on the adapter host. Forget decreases by 0.16 to 0.88 points across settings.

On the adapter host, 66\% of images fall below the gate threshold on ViT-Ti/16, 49\% on ViT-S/16, and 40\% on ViT-B/16. Gated inference costs 1.95, 1.78, and 1.69 times RanPAC's FLOPs, respectively. %
On 20-Split-CIFAR100, the rightmost group of \Cref{fig:backbones}, Router Views consistently outperform RanPAC across class orders, by 0.84 points in the mean over three orders, from 90.91\% to 91.75\% with a Holm-adjusted $p\leq0.0008$, at 1.97 times RanPAC's FLOPs, compared with 0.49 points at 1.64 times with ten tasks.

\section{Conclusion}\label{sec:conclusion}
True-task routing quantifies how TR errors limit the gains of per-task PEFT in RanPAC. With the within-task classifier held fixed, Router Views improve routing by combining heads that score the remaining classes. The ablations attribute 1.69 of the 2.25-point gain to the adapted features of the frozen modules and show that direct comparison of the same heads loses 2.92 to 6.70 points. The margin gate preserves nearly all of the ungated gain on the adapter host. Against RanPAC, accuracy improves significantly within each benchmark and forgetting decreases on all five. Across the five benchmarks, both metrics yield a Holm-adjusted $p$-value of 0.125. Without retraining, Router Views also improve NoRGa's accuracy on CIFAR-100 and ImageNet-R, with paired 95\% confidence intervals above zero, \Cref{fig:norga_transfer}.

\noindent
\textbf{Limitations and future work.}
Inference cost scales with the number of evaluated views, with each view recomputing the last three blocks. During training each view stores a Gram matrix of $10{,}000^2$ entries, and updating or merging frozen modules would invalidate the accumulated view statistics. Evaluating a stride-3 subset of views or using affine feature surrogates reduces inference cost at the expense of approximately one fifth to three fifths of the ACC gain. On CIFAR-100, where RanPAC already has high task-ID accuracy, the gain is 0.49 points. The NoRGa experiment uses checkpoints trained with the original prefix layout. Future work includes lower-cost routing, evaluation with additional hosts, and longer task sequences.

\appendix
\section*{Appendix}

\subsection{Experimental Details}\label[appendix]{app:exp_details}
The backbone is ViT-B/16~\citep{dosovitskiy2020image}, pre-trained on ImageNet-21k on the adapter host and fine-tuned on ImageNet-1k on the SSF host of ImageNet-R and ImageNet-A in \Cref{tab:main_cil_time}. %
Every run of the RanPAC host trains and tests on one NVIDIA A100 GPU with 80 GB of memory, and the modules are trained with Adam, $\beta_1 = 0.9$ and $\beta_2=0.999$. Wall-clock times in \Cref{sub_sec:cost} are medians of three test passes on such a shared GPU with preloaded images, batches of 48, and unmerged LoRA.

\noindent
\textbf{Per-task module training.} Each module updates the query, key, value, and output projections of blocks 10--12. Training uses 80\% of the current task's images for 20 epochs with cross-entropy, a temporary zero-initialized classifier, RanPAC's cosine schedule, batch size 48, and no weight decay. The optimizer resets for each task, and earlier modules remain frozen. Rank-8 LoRA has 147,456 entries per task, with $\bm{A}$ initialized as in a default linear layer and $\bm{B}$ at zero. The mask additive and mask product each have 7,077,888 entries, initialized to zero and one, respectively.

Learning-rate selection tests approximately threefold intervals on the held-out 20\% of natural-order ImageNet-R. LoRA uses $3\times10^{-4}$ from the range $10^{-4}$ to $10^{-2}$ and diverges at $10^{-2}$. The mask additive uses $3\times10^{-5}$ from $10^{-5}$ to $3\times10^{-4}$. The mask product uses $3\times10^{-3}$ from $3\times10^{-4}$ to $3\times10^{-3}$. On the same benchmark, blocks 10--12 retain 88\% of the mask-product gain of blocks 7--12 over RanPAC with half the entries. The ridge head uses all training images of task $t$ under $\mathcal{U}_t$, RanPAC's random projection, and RanPAC's regularization selection rule.

\noindent
\textbf{Class orders, splits, and seeds.} \Cref{tab:main_cil_time} uses three orders. The natural order sorts class names on CIFAR-100, WordNet identifiers on ImageNet-R and ImageNet-A, and folder names on OmniBenchmark. The NoRGa order uses Python's \texttt{random.shuffle} with seed 59 for CIFAR-100 and 43 for ImageNet-R and OmniBenchmark. ImageNet-A reuses the ImageNet-R permutation. The third order uses the NumPy permutation with seed 1993 from PyCIL and RanPAC~\cite{mcdonnell2023ranpac}, the order used in RanPAC's ImageNet-A and OmniBenchmark results.

The natural VTAB order is Resisc45, DTD, Pets, EuroSAT, Flowers. The seed-43 order is DTD, Flowers, EuroSAT, Pets, Resisc45. The seed-1993 order is Resisc45, Pets, EuroSAT, Flowers, DTD. The ImageNet-R test split holds out 20\% of each class with seed 43. ImageNet-A, VTAB, and OmniBenchmark use the fixed test splits of~\cite{zhou2023revisiting}.

\noindent
\textbf{RanPAC baseline.} The baseline uses the official code and hyperparameters~\cite{mcdonnell2023ranpac} with the study class orders and splits. The IN-21k host uses AdaptFormer~\cite{chen2022adaptformer} alongside the multilayer perceptron in each of the 12 blocks, with bottleneck width 64 and scale 0.1, which adds approximately 1.19M parameters. Adapter training on the first task runs for 20 epochs using stochastic gradient descent with learning rate 0.01, momentum 0.9, weight decay $5\times10^{-4}$, a cosine schedule, and batch size 48. RanPAC selects the ridge parameter from $10^{-8}$ to $10^{8}$ on an 80/20 training split.

For ImageNet-R and ImageNet-A, \Cref{tab:main_cil_time} uses RanPAC's published host with IN-1k fine-tuning and SSF~\cite{lian2022scaling} in all blocks, trained on the first task with the adapter host's schedule. The trainable parameter counts including the head are 0.22M for SSF and 1.20M for AdaptFormer. In RanPAC's class order, the SSF host achieves 78.80\% and 61.95\% accuracy over all test images, close to the published 77.9\% and 62.4\%. The adapter host achieves 76.48\% and 53.46\%, respectively. Splitting the fused query, key, and value projection matches module parameterization across hosts and preserves the computed features.

For VTAB, the published SSF configuration selects a ridge parameter of $10^{2}$ instead of $10^{6}$ in the final session, and accuracy over all images falls from 92.73\% to 15.25\%. For OmniBenchmark, the published host with visual prompt tuning achieves 79.21\% against the reported 79.9\%, and the adapter host achieves 79.83\% in the same order. The main comparison uses the adapter host for VTAB and OmniBenchmark.

\noindent
\textbf{Baseline configurations.} The prompt-based methods in \Cref{tab:main_cil_time} share RanPAC's three class orders, splits, and pre-trained weights, with training seed 1993. The prompt baselines use the published CIFAR-100 configurations for CIFAR-100 and OmniBenchmark and the published ImageNet-R configurations elsewhere. L2P and DualPrompt select prompts by batch majority; therefore, both methods are evaluated at batch size 1.

In \Cref{tab:p3}, all methods use ViT-B/16 fine-tuned on ImageNet-1k for ImageNet-R and ImageNet-A and pre-trained on ImageNet-21k elsewhere. Batch size 1 is used for MOS, EASE on VTAB, and TUNA on CIFAR-100, VTAB, and OmniBenchmark. EASE and MOS use benchmark-specific configurations. TUNA has no dedicated configuration for VTAB or OmniBenchmark. The comparison uses TUNA's ImageNet-R configuration on VTAB and the CIFAR-100 configuration on OmniBenchmark. Using the ImageNet-R configuration on ImageNet-A and OmniBenchmark gives 63.91\% and 74.57\% ACC, respectively, 2.36 and 1.95 points below the corresponding table values. TUNA samples class Gaussians in double precision, except in the earlier ImageNet-R run; single precision fails the positive-definiteness check on ImageNet-A.

\noindent
\textbf{Statistical comparisons.} Holm correction is applied separately to two cross-benchmark metrics against RanPAC, five benchmark-level ACC tests, six prompt comparisons per comparator, 15 single-order adapter comparisons in \Cref{tab:p3}, the four settings of \Cref{fig:backbones} absent from \Cref{tab:main_cil_time}, and two comparisons of module forms under fixed routing. These are the three IN-21k ImageNet-R backbones and 20-Split-CIFAR100. With five benchmark blocks, the smallest attainable two-sided sign-flip $p$-value is 0.0625.

The joint image bootstrap matches test images across class orders by original class and position within the class. RanPAC uses fixed test splits and preserves the within-class image order. The 95\% percentile confidence intervals for the ACC gain over RanPAC are $[0.32,0.67]$ on CIFAR-100, $[1.83,2.50]$ on ImageNet-R, $[1.22,2.85]$ on ImageNet-A, $[0.99,1.94]$ on VTAB, and $[1.44,2.10]$ on OmniBenchmark, in percentage points. For ViT-Ti/16, ViT-S/16, and ViT-B/16 on the IN-21k ImageNet-R host, the respective intervals are $[1.86,2.77]$, $[1.90,2.74]$, and $[3.04,3.87]$. For 20-Split-CIFAR100, the interval is $[0.64,1.04]$. The confidence intervals use unrounded per-task accuracies and condition on the evaluated class orders.

\section*{Acknowledgment}
Generative AI tools, Claude by Anthropic and Codex by OpenAI, assisted with language editing. The author reviewed all AI-assisted outputs and takes full responsibility for the content of this article.

\bibliographystyle{IEEEtran}
\bibliography{reference}

\begin{IEEEbiography}[{\includegraphics[width=1in,height=1.25in,clip,keepaspectratio]{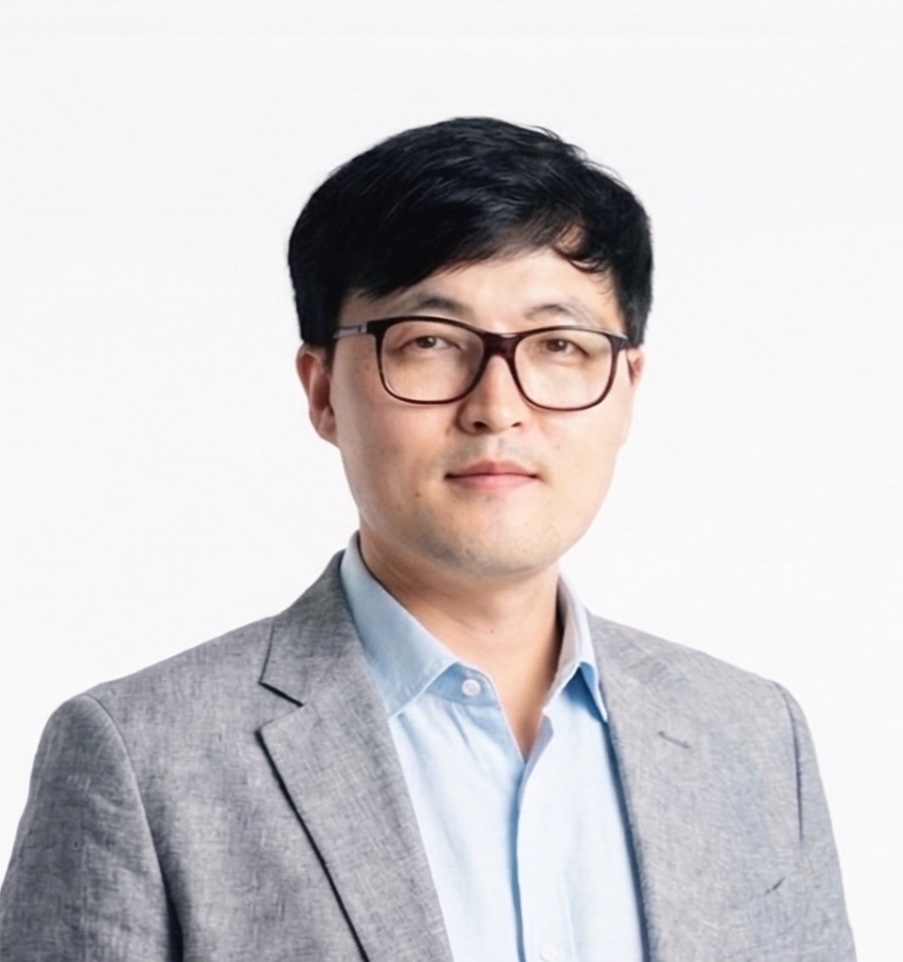}}]{Haeyong Kang}
(Member, IEEE) received the M.S. degree in systems and information engineering from the University of Tsukuba, Japan, in 2007, and the Ph.D. degree in electrical engineering from the Korea Advanced Institute of Science and Technology (KAIST), Daejeon, South Korea, in 2023, with a dissertation on forget-free continual learning. From April 2007 to October 2010, he was an Associate Research Engineer with LG Electronics. He has also worked with the Korea Institute of Science and Technology (KIST) and The University of Tokyo, and after receiving the Ph.D. degree, he was a Postdoctoral Researcher with KAIST. He is currently with Duksung Women's University, Seoul, South Korea. His research interests include continual learning and unbiased machine learning.\EOD
\end{IEEEbiography}

\end{document}